\documentclass{article}
\newcommand*{\PreprintAuthors}{Yibin Dong}
\newcommand*{\PreprintInstitutions}{Institute of Frontier and Interdisciplinary Science, Shandong University}
\newcommand*{\PreprintContact}{yibindong@sdu.edu.cn}

\usepackage{microtype,graphicx,booktabs}
\usepackage[hyperfootnotes=false]{hyperref}

\usepackage[preprint]{icml2027}
\hypersetup{pdfsubject={Preprint}}
\usepackage{amsmath,amssymb,mathtools,amsthm}
\usepackage{xurl,tikz,float}
\usetikzlibrary{plotmarks}
\newtheorem{theorem}{Theorem}[section]
\newtheorem{proposition}[theorem]{Proposition}
\newtheorem{corollary}[theorem]{Corollary}
\newtheorem{lemma}[theorem]{Lemma}
\newcommand{\E}{\mathbb E}
\newcommand{\Var}{\operatorname{Var}}

\newcommand{\ind}{\mathbf 1}

\newcommand{\tr}{\operatorname{tr}}
\newcommand{\one}{\mathbf 1}
\newcommand{\cP}{\mathcal P}
\newcommand{\cD}{\mathcal D}
\newcommand{\cC}{\mathcal C_d}
\newcommand{\rd}{\mathrm{var}}

\icmltitlerunning{When Does a Fourth Symbol Reduce Mean Squared Error?}
\begin{document}
\twocolumn[
\icmltitle{When Does a Fourth Symbol Reduce Mean Squared Error? Learning from Calibrated Two-Bit Monte Carlo Reports}
\hypersetup{pdfauthor={\PreprintAuthors}}
\begin{center}
  \textbf{\PreprintAuthors}
  \ifx\PreprintInstitutions\empty\else\\{\small\PreprintInstitutions}\fi
  \ifx\PreprintContact\empty\else\\{\small\PreprintContact}\fi
\end{center}
\icmlkeywords{Statistical learning theory, experimental design, Monte Carlo, minimax regret}
\vskip 0.3in
]
\makeatletter
\global\icml@noticeprintedtrue
\makeatother
{\let\thefootnote\relax\footnotetext{\textit{Preprint. \today.}}}
\begin{abstract}
Can two-bit Monte Carlo reports with identical conditional means and variances differ in learning efficiency? For unbiased reports with constant conditional variance, three labels force quadratic probabilities, while a fourth can encode a second moment near the current weights. For finite-support classes closed under hidden random permutations, we characterize when minimax cumulative excess variance drops from square-root to logarithmic growth and how weight precision and channel sensitivity limit the gain. The prescribed average still has identical minimax mean squared error (MSE) for both alphabets. Changing source constraints can break this tie, and alternative decoding can reduce the leading risk. Our direct four-label rule beat a tuned four-label probe on design loss in all 16 original settings but saved under $0.074\%$ in estimated total MSE, while rounded equal weights won all eight balanced controls.
\end{abstract}

\section{Introduction}
Suppose a simulation worker returns a randomized number $Q$ for a score $x$. Two systems both guarantee that $Q$ averages to $x$ and that recording adds variance $1/4$. At fixed sampling weights, averaging their reports gives exactly the same mean squared error (MSE). Can one system learn better weights from those reports? If so, does the final estimate improve?

Monte Carlo tallies often track sums and sums of squares to estimate uncertainty \citep{openmc30}. A single label can supply both $Q$ and $Q^2-1/4$ to the tally and guide the next projection. This practice motivates the two statistics. We model the link as a two-bit slot and require each rule to work over an input range.

Consider three possible inputs $1/4,1/2,3/4$. A binary sign with mean $4x-2$ suffices to estimate the mean efficiently. Its distribution cannot tell a constant midpoint from an equal mixture of the endpoints. Requiring variance information changes the problem. Three symbols now have to encode normalization and two moments. A fourth permits a change in the label probabilities that leaves all three constraints intact.

We separate three decisions.
\begin{itemize}
\item \textbf{Which projection to request?} Theorem~\ref{th:orbit} shows when unequal covariance row sums make a fourth label useful for learning weights. It separates the costs of weight precision and channel sensitivity.
\item \textbf{What if every report must be averaged?} Symmetry erases the gain in worst-case MSE. Theorem~\ref{th:independent} compares two independent-source models with the same worst oracle risk but different gains and locates the calibration tolerance at which the rate changes.
\item \textbf{What can a second reader infer?} Theorem~\ref{th:decode} allows biased estimates and compares four strictly calibrated labels against three labels subject only to variance identification. It gives a finite risk ratio, even without learning weights.
\end{itemize}

\paragraph{Relation to earlier work.}
Selecting among unbiased estimators connects bandit regret to Monte Carlo MSE \citep{neufeld12}. Tracking treatment second moments can already give logarithmic Neyman regret \citep{neopane25}. We choose a projection of correlated estimators \citep{weigel15}. Their individual values and the control variates used in regression-based integration \citep{leluc41} need not be available to the learner.

The closest feedback comparison is the full-bandit model of \citet[Theorem~5]{du21}. Its learner sees the weighted sum and trades mean against covariance risk. We assume equal means, tangent curvature and a known finite support, but observe only a calibrated label. Our question is when one additional label changes the rate within this restricted experiment. The rates for these two problems cannot be ranked directly.

Quantized covariance estimation \citep{dirksen22} allocates bits per coordinate. Here the entire projection gets two. Communication bounds \citep{barnes15,acharya22} limit the information conveyed by a channel. We also constrain which statistics each channel must preserve. As in control with uninformative optimal actions \citep{ziemann15}, the optimum can hide the parameter. Our fourth label makes a nearby action informative.
\section{One Report, Two Statistics}\label{sec:protocol}
Each round brings an independent $Y\in[0,1]^d$ from an unknown fixed law $P$, $d\ge2$, with $\E Y=\mu\one$ and covariance $\Sigma$. For $h^\top\one=0$ assume $h^\top\Sigma h\ge\rho\|h\|^2$ for a fixed $\rho>0$. Before the draw the learner chooses simplex weights $w$ in multiples of $1/M$, $M$ a power of two, and a channel. It may use past labels and public randomness. The worker sees only $x=w^\top Y$ and uses fresh private randomness to send one of at most $j$ labels with probabilities $K(x)$. There is no inspection, hidden state or auxiliary message. We charge two fixed-length forward bits per round for $j=3,4$. We do not equate entropies or charge for transmitting weights and rules.

For each fixed history and public choice, label $i$ has a known real reconstruction $Q=q_i$, possibly outside $[0,1]$. \emph{Strict calibration} requires, at every $x\in[0,1]$,
\begin{equation}\label{eq:cal}
 \E[Q\mid x]=x,\qquad \Var(Q\mid x)=1/4 .
\end{equation}
We bound $\|\sqrt{K(x)}-\sqrt{K(x')}\|_2$ by $\Lambda|x-x'|$, $\Lambda\ge10$. For example, on $(-1/2,1/2,3/2)$ use
\begin{equation}\label{eq:code3}
 K(x)=\big((1-x)^2/2,\ 1/2+x-x^2,\ x^2/2\big).
\end{equation}
Its square-root derivative has norm at most $\sqrt{3/2}$. As in nonsubtractive dithering \citep{dither15}, fixed error moments need not make the error distribution independent of the input.

\paragraph{Why require calibration?}
By testing point masses, \eqref{eq:cal} is equivalent to requiring $(Q,Q^2-1/4)$ to estimate the first two raw moments without bias for every input law.

A weaker requirement concerns the labels alone. Write $y=2x-1$. A channel \emph{identifies variance} on $[-L,L]$ if any two finite laws of $y$ there inducing the same label distribution have the same variance. This asks what repeated uses of a fixed rule identify, without prescribing scores or requiring a one-draw variance estimate.

\begin{proposition}[Cost of identifying variance]\label{pr:id}
On any nontrivial interval, variance identification is equivalent to the existence of label scores with conditional expectations $y$ and $y^2$. With three labels, every probability is then a polynomial of degree at most two on that interval.
\end{proposition}
\begin{proof}
Two indistinguishable laws and their half-mixture have the same variance. The between-means term in the mixture variance is therefore zero. Their means and second moments coincide. Any finite linear relation among probability vectors has coefficients summing to zero. Split positive and negative parts and normalize to obtain such a pair of laws. The same relation thus holds for $y$ and $y^2$, defining two linear functionals on the span of the probability vectors. Their coefficients give the scores. The converse follows by taking expectations. With three labels the matrix of normalization and scores maps $K$ to $(1,y,y^2)^\top$. These images span three dimensions, so inversion proves the claim.
\end{proof}

The mixture step is familiar from variance elicitation \citep{frongillo16}. Here the linear map to label probabilities forces a restriction on every ternary likelihood. The required input laws need not all occur in one experiment.

\paragraph{When must the noise cost be constant?}
Let $\cC$ consist of all sources in our model on $\{1/4,1/2,3/4\}^d$ with $\rho=1/(64d)$. Fix a single mean-preserving rule for all weights. Let $r(x)$ be its conditional recording variance.

\begin{proposition}[A weight-independent noise charge]\label{pr:affine}
The expected charge $\E_P r(w^\top Y)$ is independent of grid action $w$ simultaneously for all $P\in\cC$ if and only if $r$ is affine on the attainable grid. If $r(x)=r(1-x)$ there, it is constant there.
\end{proposition}
\begin{proof}
Normalize a coordinate by $t=2(x-1/4)$ and subtract the chord of $r$ in these units, leaving $f(0)=f(1)=0$. Affine charges are invariant because all coordinate means agree. For necessity, any equal-mean three-level test law can be mixed equally with independent fair endpoint coordinates. The mixture has tangent curvature at least $1/32$ in original units. Subtract the baseline invariance to recover invariance for the test law.

Use only two coordinates, copying the first into any others. Give the second weight $t=j/M$, $0\le j\le M$. A fair swap of $(0,1)$ gives $f(t)+f(1-t)=0$. Next use $(0,1/2)$ and $(1,0)$ with probabilities $2/3,1/3$. Comparison with the first vertex gives $2f(t/2)+f(1-t)=0$. Reflection gives $2f(1-t/2)+f(t)=0$. Together these bound the maximum absolute value on $\{j/(2M):0\le j\le2M\}$ by half itself. This is the entire attainable grid.
\end{proof}

Invariance prevents a policy from favoring an action by lowering its recording noise. It says nothing between grid points and does not fix the value $1/4$. Section~\ref{sec:decode} quantifies the cost of requiring variance identification beyond the inputs actually encountered. Appendix~\ref{app:front} isolates the effect on four inputs and shows how it can vanish when signed errors cancel across public choices.
\section{Learning the Projection}\label{sec:design}
Write $V(w)=w^\top\Sigma w$ and $u_0=\one/d$. Let $w_*$ minimize $V$ on the continuous simplex, with value $v_*$. The design loss relative to this optimum is
\[
 D_T(P)=\sum_{t=1}^T\E_P[V(w_t)-v_*].
\]
For each class define $\cD_j=\inf_\pi\sup_P D_T(P)$ and $U_j=\inf_\pi\sup_P\E_P(\bar Q-\mu)^2$, where $\pi$ ranges over admissible policies and $\bar Q=T^{-1}\sum_tQ_t$ includes every round.

\begin{lemma}[What the average pays]\label{le:risk}
For each policy and source,
\begin{equation}\label{eq:risk}
 \E_P(\bar Q-\mu)^2=\frac{v_*+1/4}{T}+\frac{D_T(P)}{T^2}.
\end{equation}
\end{lemma}
Indeed, $Q_t-\mu$ are martingale differences with conditional second moments $V(w_t)+1/4$. The first term is the risk of a continuous-weight oracle subject to the same recording cost. An oracle observing exact scalar scores pays only $v_*/T$.

\begin{lemma}[An adjustable fourth probability]\label{le:channel}
Let $b=x-1/2$. Use the four reconstructions
\[
  1/2+(-3/4,-1/16,1/16,3/4).
\]
For a function $u=u(x)$, set
\[
 \begin{aligned}
 P_o&=(63+256b^2)/143,\quad E=4u/9,\\
 D&=4b/3-u/27.
 \end{aligned}
\]
The reporting probabilities, in the same order, are
\[
 \begin{aligned}
 K=\tfrac12\big(&P_o-D,\ 1-P_o-E,\\
               &1-P_o+E,\ P_o+D\big).
 \end{aligned}
\]
If $|u(x)|\le1$ and $|u(x)|\le1/8$ for $|b|>3/16$, the rule is strictly calibrated and the label score $A'=(0,-1,1,0)$ has conditional mean $4u/9$. For $R\ge2$, a $4R$-Lipschitz $u$ requires sensitivity at most $10R$.
\end{lemma}
The total mass on the outer pair fixes the second moment about $1/2$. The two probability differences jointly preserve the mean. Appendix~\ref{app:design} verifies feasibility. To encode a product of two coordinates, interpolate $u$ at their projected inputs whenever these inputs are sufficiently far apart.

\paragraph{Which sources reward learning?}
Let $\cP$ be a nonempty class of laws supported on a known finite set $\mathcal S$. Each law may use a subset. Suppose $\cP$ is closed under applying an independent, unobserved coordinate permutation to each fresh draw, for any fixed distribution over permutations. This is stronger than closure under relabeling. Write $\Pi=I-\one\one^\top/d$. Let $w_b$ divide $M$ units as evenly as possible and set $e_M=\|w_b\|^2-1/d$.

\begin{samepage}
\begin{theorem}[When the alphabet changes design loss]\label{th:orbit}
Let $T\ge2$ and assume strict calibration. If some $P\in\cP$ has unequal covariance row sums ($\Pi\Sigma_P\one\ne0$), then
\begin{align}
 \cD_3&\asymp\sqrt T+T/M^2,\label{eq:three}\\
 \cD_4&\asymp\log T+\sqrt T/\Lambda+T/M^2.\label{eq:four}
\end{align}
The constants may depend on the fixed class, support, dimension and curvature. If every member has equal row sums, both losses equal
\[
 T e_M\sup_{P\in\cP}\tr(\Pi\Sigma_P)/(d-1).
\]
\end{theorem}
\end{samepage}

\paragraph{Proof idea.}
Each row sum is the covariance of one coordinate with the sum of all coordinates. Perturbing permutation probabilities around a symmetric source moves the optimum by order $|\theta|$. A ternary rule senses the change only through a second moment. Its one-step divergence is at most $C\theta^2\|w-u_0\|^2$, even with unlimited sensitivity. With four labels the bound acquires a factor $\Lambda^2$, allowing small changes in projection to carry more information.

For the upper bound, three labels suffice to estimate $\E YY^\top$ by probing vertices and midpoints. Four can estimate entries while staying near the current minimizer. On a retained face, a small weight perturbation separates candidate inputs. Lemma~\ref{le:channel} then encodes a random entry of $YY^\top$. A confidence test excludes provably suboptimal coordinates to control first-order cost at the boundary. Appendix~\ref{app:design} proves both bounds.

With unequal row sums in some member, $M\ge\sqrt T$ and $\Lambda\ge10\sqrt T$ suffice for the logarithmic separation. Fixed sensitivity leaves a square-root term. At fixed $M$, comparison to continuous weights can make both losses linear. The two bits pay for the report alone.
\subsection{A Direct Rule on Three Levels}\label{sec:direct}
The general construction can be expensive. Its starting scale grows with the number of candidate pairs, and its required sensitivity increases as their spacing shrinks. For $Y=\one/2+S/4$, $S\in\{-1,0,1\}^d$, $2\le d\le4$, the direct rule D4 uses the same estimation and optimization steps with smaller scores.

\begin{enumerate}
\item At the start of a doubling block perturb the current grid action by $O(1/M)$ so all distinct retained input vectors have distinct scalar projections. Keep this action fixed.
\item Cycle through unordered pairs $i\le j$ on the retained face. At a projected knot encode $u=S_i S_j$ by setting the difference of the two inner label probabilities to $u/2$. Compensate with the outer probabilities to keep \eqref{eq:cal}. Thus the inner signed indicator divided by eight estimates the centered product $S_iS_j/16$.
\item Fit the matrix from that block. Minimize its quadratic on the face. Remove a coordinate only with a certified positive gap or row dominance. After the learning prefix, round the latest fit and freeze the action.
\end{enumerate}

This works because centering at $1/2$ changes the second moment matrix by a constant multiple of $\one\one^\top$, immaterial on the simplex. No value of $\mu$ is needed. For dyadic $M$ with $4096\le M\le\sqrt T$ and $\Lambda\ge10M$, D4 attains the four-label upper order of Theorem~\ref{th:orbit} on this grid (Appendix~\ref{app:direct}). It needs at most $3^d$ distinct input values per pair. Section~\ref{sec:checks} tests both this specialization and the original construction.
\section{When the Gain Vanishes}\label{sec:tie}
Optimizing the two terms in \eqref{eq:risk} against separate worst sources can give the wrong answer.
\begin{proposition}[A common worst risk]\label{pr:tie}
On every class of Theorem~\ref{th:orbit},
\[
 TU_3=TU_4=\sup_{P\in\cP}\left\{
 \tfrac14+V_P(u_0)+e_M\frac{\tr(\Pi\Sigma_P)}{d-1}\right\}.
\]
\end{proposition}
\begin{proof}
A uniformly permuted $w_b$ has mean $u_0$ and covariance $e_M\Pi/(d-1)$ by symmetry and trace. This attains the display. Conversely, uniformly permute the source. The new covariance has no cross term between $u_0$ and the tangent space and is isotropic there with eigenvalue $\tr(\Pi\Sigma_P)/(d-1)$. Every grid action is at least $\sqrt{e_M}$ from $u_0$ by balancing integer counts. Apply \eqref{eq:risk} to this source for each $P$. If all row sums are equal within each source then $u_0=w_*$ throughout, giving also the exact design claim of Theorem~\ref{th:orbit}.
\end{proof}

This equality is a statement about worst risk. It permits strict improvements on particular sources. Two changes break the argument in different ways. Independence need not survive hidden permutation mixing. An unrestricted reader need not pay the conditional variance of $Q$.

\section{Can the Average Itself Improve?}\label{sec:ind}
Take two independent coordinates $Y_i=1/2+S_i/4$, where $S_i\in\{-1,0,1\}$ and
\[
 \Pr(S_i=\pm1)=(p_i\pm b)/2,\quad
 p_i\in[\tfrac14,\tfrac34],\ |b|\le\tfrac18.
\]
The activity rates $p_i$ and the common sign bias $b$ are unknown. A fixed sum budget caps average activity. A product budget caps simultaneous activation and allows more imbalance. Define
\[
 \begin{aligned}
 s&=(p_1+p_2)/2, & c&=(p_1-p_2)/2,\\
 a&=s-b^2, &z&=w_1-w_2.
 \end{aligned}
\]

\paragraph{A controlled relaxation.}
Choose $w$ first, then draw a fresh public coin $C$. On each public branch retain mean $x$ but allow variance $1/4+r_C(x)$. With $d_C=\sup_{x\in[0,1]}|r_C(x)|$ require, after each history and action,
\begin{equation}\label{eq:slack}
 \|d_C\|_{L^p(C)}\le\kappa,\qquad \E_C r_C(x)=0\quad\forall x .
\end{equation}
This preserves the recording charge after averaging over the coin. Let $U_j(\kappa)$ denote minimax MSE for $\bar Q$ at fixed $p$. Put $\alpha=\min(p,2)$.
\begin{lemma}[A common oracle]\label{le:common}
On either $p_1+p_2\le1$ or $p_1p_2\le1/4$, the worst continuous calibrated oracle risk is $A_T=17/(64T)$. For any policy obeying \eqref{eq:slack},
\begin{align}
 32T^2\{\E(\bar Q-\mu)^2-A_T\}
 &=T(a-1/2)\nonumber\\
 &\quad+\sum_t\E[a z_t^2+2c z_t].\label{eq:pair}
\end{align}
\end{lemma}
Indeed $32V=a(1+z^2)+2cz$ by independence. The minimum is $a-c^2/a\le p_1p_2/s\le\sqrt{p_1p_2}$ in these units, with the bound $1/2$ attained at $p_i=1/2,b=0$. The fresh coin preserves \eqref{eq:risk}.

\begin{lemma}[What the sign of imbalance costs]\label{le:post}
Take equally likely alternatives $c=\pm h$, $b=0$, $s=\sqrt{1/4+h^2}$, $0<h\le1/8$. For three labels on a frozen branch with $d_C\le1/512$, the conditional expected squared change of the posterior mean of $c$ in one round is at most
\[
 (13/8)h^4(|z|+32d_C)^2 .
\]
\end{lemma}
At $z=0$ swapping the two activities leaves the entire scalar law unchanged. Even an unrestricted scalar encoder cannot distinguish the swap there. Small nonzero contrasts are informative but cost order $z^2$ in design loss.

\begin{theorem}[Final MSE and calibration tolerance]\label{th:independent}
Let $M=\sqrt T\ge64$ be dyadic, $\Lambda\ge10M$ and $0\le\kappa\le9/64$.

\emph{Sum budget.} Both risks equal $A_T$.

\emph{Product budget.} Write $G_j=T^2(U_j(\kappa)-A_T)$. Uniformly for $1\le p\le\infty$,
\begin{equation}\label{eq:gap}
 G_3\asymp\min\{\sqrt T,\kappa^{-\alpha}\},\qquad G_4\asymp1,
\end{equation}
where $0^{-\alpha}=\infty$. For $p=\infty$ and $\kappa\le1/512$, the finite bounds are $G_4<0.174$ and
\begin{equation}\label{eq:certificate}
 G_3>0.0044\min\{\sqrt T,(64\kappa)^{-2}\}\ge0.2816 .
\end{equation}
\end{theorem}

\paragraph{Why the exponent changes.}
The learning bound depends on a squared error capped at a constant. For $0\le t\le1$,
\[
 \sup_{D\ge0,\ \|D\|_p\le t}\E\min(1,D^2)=t^\alpha.
\]
For $p<2$ bound by $D^p$ and take $D=1$ with probability $t^p$, zero otherwise. For $p\ge2$ use $\|D\|_2\le t$ and take $D=t$. Lemma~\ref{le:post} for small $d_C$ and full observation for large $d_C$ give expected squared posterior change at most $Ch^4(z^2+\kappa^\alpha)$. Sum orthogonal increments for the lower bound (Appendix~\ref{app:pair}).

Four labels detect single-coordinate activity at contrasts $\pm2/M$. Three can modulate an outer-label probability with a fair public sign. For $p\ge2$ use amplitude proportional to $\kappa$ every round. For $p<2$ use constant amplitude on a fraction of order $\kappa^p$ and reweight the learning statistic. The tally still averages every report. Both constructions estimate $c$ on the first quarter of the draws and freeze a rounded action thereafter.

The crossover is $\kappa\asymp T^{-1/(2\alpha)}$. A fixed positive tolerance eventually removes the order difference. The shared $A_T$ dominates even at zero tolerance.
\section{A Second Reader of the Same Labels}\label{sec:decode}
Return to the three-level class $\cC$ of Proposition~\ref{pr:affine}. This class satisfies Theorem~\ref{th:orbit}. For example, add a fair signed spike $\pm e_J/4$ to $\one/2$, with probabilities for $J$ proportional to $(5/4,3/4,1,\dots,1)$. Its covariance is diagonal with unequal row sums. Proposition~\ref{pr:tie} still gives equality for the prescribed average.

\paragraph{Allowing a different estimate.}
Now allow a reader to compute \emph{any} estimate from the transcript, including a biased one. Define $W_j=\inf_{\pi,\widehat\mu}\sup_{P\in\cC} T\E_P(\widehat\mu-\mu)^2$ under strict calibration. Define $W_3^{\rd}(L)$ by replacing \eqref{eq:cal} with variance identification for every frozen channel on $|2x-1|\le L$, $1/2\le L\le1$. The same sensitivity limit applies. Thus $W_3^{\rd}(L)\le W_3$. Put
\[
 B_d=1-1/(8d),\quad
 r_M^2=1/4-4\rho(1-\|w_b\|^2),\ k=\sqrt T .
\]
A ternary rule may choose any two scores, even if neither could serve as the prescribed tally. A separation against this larger class cannot be explained by the numerical noise charge alone.

\begin{theorem}[Final risk with unrestricted decoding]\label{th:decode}
For every $T\ge1$, every grid and $\Lambda\ge10$,
\begin{align}
 W_4&\le \tfrac1{16}\left(\frac{k}{1+k}\right)^2,\nonumber\\
 \frac{W_4}{W_3^{\rd}(L)}
 &\le\left(\frac{1/B_d+k/(L+r_M)}{1+k}\right)^2.\label{eq:ratio}
\end{align}
For $L=1$ the ratio is below $0.758$ for all $T$, below $0.515$ at $T=64$, and has limit superior below $0.455$.
\end{theorem}

\paragraph{Even with extra observations.}
As a stress test, let only the ternary reader request up to $m$ full vectors, deciding immediately after each label whether to inspect that draw. The bound in \eqref{eq:ratio} then holds multiplied by
$1+m(L+r_M)^2/(TB_d^2)$.
For $L=1$ and $T=64$, even $m=16$ gives a ratio below $0.845$. This deliberately favors the ternary reader and is separate from the equal-budget comparison.

\paragraph{A concrete reader.}
The four-label code uses only a vertex. It supports both the original calibrated tally and a sign $H$ with conditional mean $4x-2$ at the three possible vertex inputs. The second reader shrinks $\bar H$ toward zero and reports $1/2+k\bar H/[4(1+k)]$. The leading risk changes because the reader need no longer average recording noise. At $M=1$ the very same code, read as $\bar Q$, has worst scaled MSE $5/16$ because a vertex has variance at most $1/16$, attained by fair endpoint signs. Thus no change of action or encoder is required to switch readers.

\begin{figure}[t]
\centering
\begin{tikzpicture}[x=1.00cm,y=4.25cm,font=\footnotesize,line width=.60pt]
\definecolor{lake}{RGB}{13,85,129}
\definecolor{clay}{RGB}{157,61,20}
\foreach \y in {0.4,0.6,0.8,1.0}{
 \draw[black!30] (0,\y)--(6,\y);
 \node[left] at (0,\y) {\y};}
\foreach \x/\a in {0/0.5,1.2/0.6,2.4/0.7,3.6/0.8,4.8/0.9,6/1.0}{
 \node[below] at (\x,.4){\a};}
\draw[black!80] (0,1.04)--(0,.4)--(6,.4);
\draw[lake,very thick,domain=0:6,samples=60] plot (\x,{1/(1+\x/12)^2});
\draw[clay,line width=1.0pt,dash pattern=on 3.2pt off 2pt,domain=0:6,samples=60] plot (\x,{((16/15+8/(1+\x/12))/9)^2});
\node[clay,anchor=west] at (2.32,.91) {Bound at $T=64$};
\draw[clay] (3.3,.86)--(2.65,.725);
\node[lake,anchor=west] at (.22,.505) {Exact limit};
\draw[lake] (1.52,.54)--(2.48,.671);
\node at (3,.205){Variance identification radius $L$};
\node[rotate=90] at (-1.01,.72){Risk ratio};
\end{tikzpicture}
\caption{\textbf{A wider calibration range separates the risks.} For $M=1$ and $d=2$, the dashed curve bounds $W_4/W_3^{\rd}(L)$ at $T=64$. The solid curve gives the limit as both $T$ and $\Lambda_T$ grow. The limiting risks coincide at $L=1/2$. Both curves are analytical.}\label{fig:range}
\end{figure}
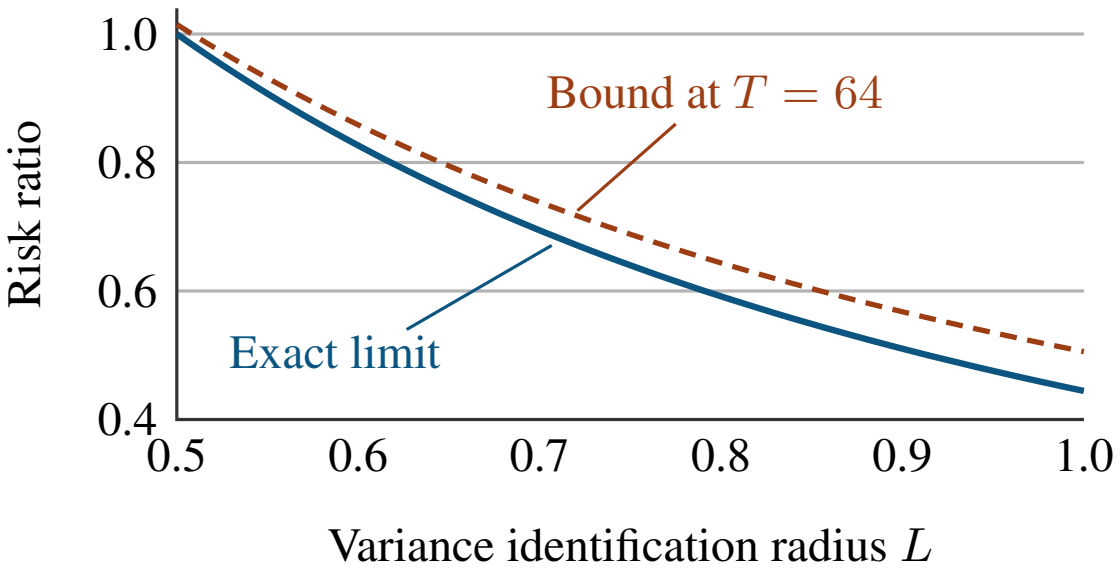

\paragraph{Why arbitrary decoding cannot close the gap.}
On a family of correlated signs indexed by $\theta$, the mean is $1/2+B_d\theta/4$ and $\E y^2\ge r_M^2$ for every action. The nonnegative quadratic probabilities of Proposition~\ref{pr:id} limit the one-step Fisher information to
\[
 \frac{B_d^2}{(L+r_M)^2(1-\theta^2)} .
\]
Classical quantizer design already optimizes asymptotic efficiency \citep{venk34}. Here a common information bound covers every admissible ternary rule. A weighted score argument over adaptive rounds gives \eqref{eq:ratio} without assuming unbiasedness. The decisive factor is the interval on which a quadratic must remain nonnegative. Appendix~\ref{app:reader} proves the inequality and its sharp asymptotic counterpart.

\begin{corollary}[How much range matters]\label{co:limit}
For fixed $d,M,L$ and $\Lambda_T\to\infty$,
\[
 W_3^{\rd}(L)\longrightarrow (L+r_M)^2/16 .
\]
At $M=1$, $W_4\to1/16$. The limiting ratio against the weaker ternary class is $4/9$ for $L=1$ and $1$ for $L=1/2$.
\end{corollary}
Figure~\ref{fig:range} illustrates the role of calibration range. With pointwise unbiasedness on $[0,1]$ and only an upper bound on conditional variance, three labels attain the same vertex limit (Appendix~\ref{app:reader}). The gain depends on what a reusable channel must identify.
\section{What Improves at Finite Horizons?}\label{sec:checks}
\paragraph{A finite calculation with both signs of the effect.}
For Theorem~\ref{th:independent} at $T=4096$, $b=0$, we sum over the first 1024 scores and randomized rounding (Table~\ref{tab:effects}, top). At balance the four-label strategy pays to learn unnecessary weights. With uneven activity it saves $0.685\%$ against equal weights. These pointwise comparisons use a fixed policy. The theorem concerns minimax risk.

\begin{table}[t]
\caption{\textbf{Design loss and final MSE.} Top, $T$ times MSE for two product-budget laws. The continuous-weight oracle pays for recording. Bottom, design loss ratios and percentage savings in total MSE for the first method relative to the second across 16 test settings. Negative savings indicate higher MSE.}\label{tab:effects}
\centering\small
\begin{tabular*}{\linewidth}{@{\extracolsep{\fill}}lrrr@{}}
\toprule
$(p_1,p_2)$ & Oracle & Equal & Four \\
\midrule
$(1/2,1/2)$ & .265625 & .265625 & .265662\\
$(3/4,1/3)$ & .264423 & .266927 & .265099\\
\bottomrule
\end{tabular*}
\smallskip

\begin{tabular*}{\linewidth}{@{\extracolsep{\fill}}lrr@{}}
\toprule
Methods & Design ratio & MSE saved (\%)\\
\midrule
M4 / M3 & $.602$--$.727$ & $ .0029$ to $.0955$\\
T4 / S3 & $.365$--$.476$ & $ .0029$ to $.1312$\\
P4 / M3 & $1.182$--$8.328$ & $-1.6157$ to $-.0016$\\
\bottomrule
\end{tabular*}
\end{table}

\paragraph{Why revisit the adaptive rule?}
The locked study used 512 fresh histories per method and setting, crossing $d=3,4$ and $T=2^{24},2^{32}$ with two test laws per dimension and two input disturbance levels. We fixed $M=4096$, $\Lambda=40960$ and $2T$ bits, tuning six choices per method on separate laws. We simulated sufficient counts and converted mean design loss to expected MSE via \eqref{eq:risk}, adding the known shift variance to both arms. We report estimated risks, not realized squared errors.

M3 and M4 probe moments with a common outer radius. S3 and T4 use validation-selected codebooks. With half as many probes, T4 improves on S3 by $52.4$--$63.5\%$ in design loss but saves at most $0.132\%$ in total MSE. P4, a four-label adaptive rule, estimates products via a random pivot. It explored for half the horizon, removed no coordinate and lost to M3 in every cell. Conditional on tuning, all 48 approximate simultaneous 95\% intervals for design differences exclude zero.

\paragraph{Does P4 lose because it adapts?}
We varied feedback scores while holding budgets and update schedules fixed. S3c rescores S3's counts, and P4c uses a less noisy pivot than P4.

With 96 fresh histories per method and setting, P4c beat M3 in all eight long settings and lost in all eight short ones. It beat T4 in mean design loss only at $d=3$, $T=2^{32}$. Appendix~\ref{app:checks} gives both protocols. These comparisons test finite costs. They do not test alphabet optimality or unrestricted decoding.

\begin{table}[t]
\centering\small
\caption{\textbf{Mean design loss on single-spike laws.} Lower is better. L3 and L4 implement the proof with 32 histories each. D4 and Fixed share the direct score and $T/4$ learning draws, with 128 histories each. Fixed holds the initial separating action and fits once. Table~\ref{tab:se} gives standard errors and controls.}\label{tab:bridge}
\begin{tabular*}{\linewidth}{@{\extracolsep{\fill}}crrrr@{}}
\toprule
$(d,\log_2 T)$ & L3 & L4 & Fixed & D4\\
\midrule
$(3,24)$ & 68\,247 & 138\,495 & 5\,323 & 70\\
$(3,32)$ & 2\,992\,006 & 930\,021 & 1\,356\,082 & 105\\
$(4,24)$ & 55\,602 & 126\,498 & 3\,868 & 197\\
$(4,32)$ & 5\,873\,224 & 2\,611\,062 & 973\,813 & 304\\
\bottomrule
\end{tabular*}
\end{table}

\paragraph{Can we run the proof itself?}
The pivot differs from the construction in Theorem~\ref{th:orbit}. We ran that construction on $Y=\one/2\pm e_J/4$ with a fair sign, $\Pr(J=i)\propto i$, $M=\sqrt T$ and $\Lambda=10M$. L3 probes vertices and midpoints. L4 separates candidate inputs and uses the raw score $18A'$. L4 loses to L3 at $T=2^{24}$ but wins at $T=2^{32}$ (Table~\ref{tab:bridge}). Even a balanced action beats L4 at the shorter horizon. Rates alone offer little guidance here.

\paragraph{What changed in D4?}
The score for a product centered at $1/2$ has magnitude at most $1/8$ for D4 and $9/4$ for P4c. Their squared bounds differ by a factor of 324 before fitting. D4 also assigns pairs deterministically and changes the projection (Table~\ref{tab:map}). Fixed and a shorter probe lose to D4 in all four spike settings. Updating and pooling change together. Halving D4's contrast with its action rule fixed raises mean loss in every original setting.

\paragraph{Fresh comparisons across 32 settings.}
We kept the selected probe budgets and added eight mixture settings and eight balanced controls to the original 16. The mixture induces correlation. The controls have independent, exchangeable activities. We drew 128 independent histories per stochastic arm and setting. D4 learned for $M\sqrt T/4$ rounds, then fixed its grid action. We simulated sufficient counts from label probabilities. The learner saw no latent inputs. All rounds count toward risk and communication.

\begin{table}[t]
\centering\small
\caption{\textbf{Large design gains, small MSE savings.} Ranges across the 16 original settings with fresh histories. Each ratio divides D4's mean design loss by the comparator's. Savings refer to total MSE when averaging all reports. Appendix~\ref{app:fresh} covers all 32 settings. Its intervals apply only to design loss differences.}\label{tab:fresh}
\begin{tabular*}{\linewidth}{@{\extracolsep{\fill}}lrr@{}}
\toprule
Comparator & Design ratio & MSE saved (\%)\\
\midrule
M3 & .00204--.01313 & .00763--.26984\\
S3c & .00337--.02346 & .00449--.17075\\
T4 & .00683--.05149 & .00242--.07365\\
P4 & .00096--.00193 & .01058--1.86976\\
P4c & .00517--.01272 & .00153--.50713\\
\bottomrule
\end{tabular*}
\end{table}

D4 beat all five comparators in Table~\ref{tab:fresh} on mean design loss in all 32 settings. Conditional on the laws and prior tuning, all 160 approximate simultaneous 95\% intervals for the differences exclude zero after adjustment for 288 contrasts (Appendix~\ref{app:fresh}).

\newpage
\paragraph{How much does total MSE fall?}
Table~\ref{tab:fresh} reports the original 16 settings. Compared with the tuned four-label probe T4, D4 saved less than $0.074\%$ in estimated total MSE in every one of them. Rounded equal weights beat D4 in all eight balanced controls. Extending D4's prefix to half the horizon reduced mean loss in 28 of 32 settings, so the proof schedule leaves room for improvement.

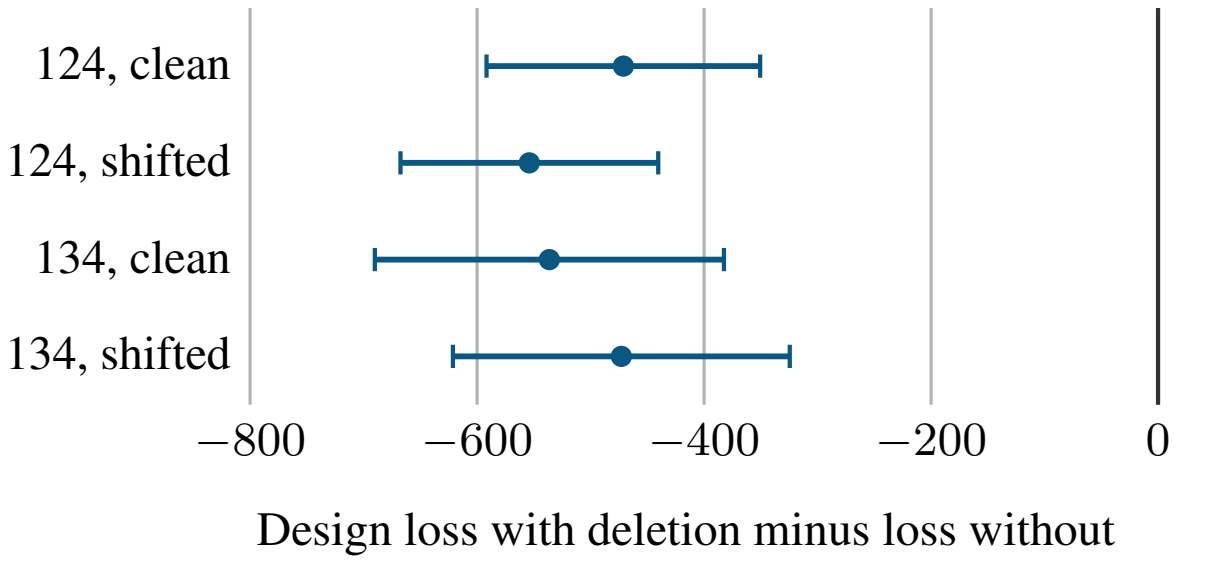
\begin{figure}[!ht]
\centering
\begin{tikzpicture}[x=.0075cm,y=.64cm,font=\footnotesize,line width=.60pt]
\definecolor{lake}{RGB}{10,88,129}
\foreach \x in {-800,-600,-400,-200,0}{
 \draw[black!30] (\x,.5)--(\x,4.6);
 \node[below] at (\x,.5){$\x$};
}
\draw[black!80,line width=.8pt] (0,.5)--(0,4.6);
\foreach \y/\id/\lo/\mid/\hi in {
4/{124, clean}/-591.7/-471.1/-350.6,
3/{124, shifted}/-667.5/-554.0/-440.4,
2/{134, clean}/-690.1/-536.3/-382.5,
1/{134, shifted}/-621.3/-472.9/-324.5}{
 \node[anchor=east] at (-800,\y){\id};
 \draw[lake,line width=1.1pt] (\lo,\y)--(\hi,\y);
 \draw[lake,line width=.8pt] (\lo,\y-.12)--(\lo,\y+.12) (\hi,\y-.12)--(\hi,\y+.12);
 \fill[lake] (\mid,\y) circle (2pt);
}
\node at (-416,-.83){Design loss with deletion minus loss without};
\end{tikzpicture}
\caption{\textbf{Deleting an inactive coordinate.} D4 at $d=4$, $T=2^{32}$. The triples 124 and 134 give relative selection probabilities for the first three coordinates. Clean runs use the exact projection. Shifted runs add a fair $\pm1/65536$ to the projection. Points show mean differences from 128 independent histories per arm. Bars give approximate simultaneous 95\% intervals. Negative values favor deletion (Appendix~\ref{app:remove}).}\label{fig:del}
\end{figure}
\paragraph{Did deletion help?}
In the original four-dimensional sources the fourth coordinate is inactive at the optimum. D4 identified it in only 4 of 512 shorter histories and all 512 longer ones. No optimal positive coordinate was removed. In a separate follow-up with independent streams, disabling deletion increased design loss in each of the four long settings. Enabling it saved $45.4$--$55.7\%$ of design loss there (Figure~\ref{fig:del}). Appendix~\ref{app:experiments} gives the controls, uncertainty and a separate check of the original threshold.
\paragraph{Why are the two savings so different?}
At $d=3$, $T=2^{24}$, profile $124$ without disturbance, estimated design loss falls from $1751.1$ for T4 to $47.8$ for D4. In the same units the common term in \eqref{eq:risk} is $T(v_*+1/4)>4.3$ million. Even perfect weights could save less than $0.041\%$ of T4's total MSE here. Section~\ref{sec:decode} shows why changing the reader can matter more.

\paragraph{Limitations.}
The faster design rate assumes clean scalar inputs, exact arithmetic, known finite support and fixed dimension. The general construction can require exponential search. High sensitivity can amplify small input errors. We tested one shift model on synthetic laws. The bit count alone implies no gain in throughput or general simulation speedup.

\paragraph{Conclusion.}
The fourth label can reveal a matrix entry without moving far from a good projection. This changes the cost of learning weights. Whether it improves the estimate also depends on the source class and on what the reader is allowed to do with the labels.

\section*{Impact Statement}
A small reporting budget can hide costs in precision, control traffic and computation. In simulations used to guide decisions, mistaking lower design loss for a comparable gain in accuracy could lead to too few draws and overstated confidence. We recommend reporting total error alongside communication and computation costs.

\section*{AI Disclosure Statement}
The author used generative AI tools from OpenAI to help derive theoretical results, draft proofs, and check individual proof steps. These tools also helped the author write simulation code, design experiments, analyze results, and polish the language of the manuscript. The author reviewed the work and takes full responsibility for its contents.

\clearpage
\onecolumn
\appendix

\section{Learning Weights on a Finite Support}\label{app:design}

\paragraph{Proof of Lemma~\ref{le:channel}.}
With $b=x-1/2$ the first two centered raw moments are $3D/4+E/16=b$ and $(1+143P_o)/256=1/4+b^2$. The outer margin $P_o-|D|$ is at least $63/143-143/576-1/27$ by completing the square. The inner margin $1-P_o-|E|$ is at least $1-72/143-4/9$ in the central region and $16/143-1/18$ outside. Each probability thus exceeds $1/40$. At differentiability points,
\[
 \|(\sqrt K)'\|^2\le10\big((P_o')^2+((D')^2+(E')^2)/2\big)
 \le10\left[(256/143)^2+\tfrac12\{(4/3+4R/27)^2+(16R/9)^2\}\right]\le100R^2 .
\]
Integrate the absolutely continuous square roots. The claimed score mean is the inner probability difference.

\subsection{Lower Bounds for Theorem~\ref{th:orbit}}
Proposition~\ref{pr:tie} settles the symmetric case. For the other case take $\mathcal S$ closed under permutations by enlarging it if necessary and let $a,b$ be its smallest and largest coordinate entries. Constants below may depend on the fixed model.

Now choose $P\in\mathcal P$ with $\Pi\Sigma_P\mathbf1\ne0$. Relabel so that $v=e_1-e_2$ satisfies $v^\top\Sigma_P\mathbf1\ne0$, and denote the transposition by $\tau$. Let $P_0$ average all $d!$ permutations of $P$, counting multiplicities. Set
\[
 P_\theta=P_0+\theta(P-\tau P)/d!,\qquad |\theta|\le1/2 .
\]
Only two permutation weights change and both remain positive. All means equal $\mu\mathbf1$. On the support of $P_0$, write $P_\theta=P_0(1+\theta g)$, where $|g|\le1$ and $g(\tau y)=-g(y)$. The covariance is $\Sigma_0+\theta H$ with $H=(\Sigma_P-\tau\Sigma_P\tau^\top)/d!$. In particular $v^\top H\mathbf1=2v^\top\Sigma_P\mathbf1/d!\ne0$. The tangent restriction of $\Sigma_0$ is $\lambda I$ for some $\lambda\ge\rho$. In a neighborhood of zero the minimizer is interior and smooth, since the tangent normal equations have an invertible coefficient matrix and the solution at zero is $u_0$. Its derivative is
\[
 w_*'(0)=-\Pi H u_0/\lambda\ne0.
\]
Shrink to a fixed interval about zero so that one coordinate has derivative of constant sign bounded away from zero. For any two parameters there the optimizers are separated by at least a constant times the parameter difference. Write $\ell_\theta(w)=V_\theta(w)-v_{*,\theta}$. Then $\ell_\theta(w)\ge\rho\|w-w_*(\theta)\|^2$ and $\ell_0(w)=\lambda\|w-u_0\|^2$.

\paragraph{Three symbols, including arbitrarily sensitive rules.}
Fix a history, all preassigned randomness and the action. For each symbol let $q(x)$ be its probability at clean projection $x$, with the rule frozen. The score identities in Proposition~\ref{pr:id} imply $q(x)=\alpha x^2+\beta x+\gamma$ on $[a,b]$. This polynomial is nonnegative there. Write $Z=w^\top Y$, $\bar Y=\mathbf1^\top Y/d$ and $p_\theta=\E_\theta q(Z)$. Then
\[
 p_\theta-p_0=\theta\alpha w^\top H w,\qquad
 |w^\top H w|\le C\|w-u_0\|,
\]
since $u_0^\top H u_0=0$. The constants below do not depend on the codebook.

For $w_i\ge1/(2d)$ for all $i$, we claim $p_0\ge c|\alpha|$ for a fixed $c>0$. If $\alpha\ge0$, then $p_0=q(\E_0 Z)+\alpha\Var_0 Z\ge\alpha\Var_0\bar Y$. The last variance is positive since $\operatorname{Cov}_P(v^\top Y,\mathbf1^\top Y)\ne0$, and permuting leaves the sum invariant. For $\alpha<0$, the chord between the endpoint values gives $q(x)\ge|\alpha|(x-a)(b-x)$. Both $Z-a$ and $b-Z$ are at least half their counterparts at $\bar Y$. Consequently
\[
 p_0\ge \tfrac14|\alpha|\E_0[(\bar Y-a)(b-\bar Y)] .
\]
The expectation is positive because some supported vector is nonconstant. Since $p_0\le1$, we have $\alpha^2/p_0\le c^{-2}$ when $p_0>0$. As $p_\theta\ge p_0/2$, the chi-square bound gives symbol KL from zero to $\theta$ at most $C\theta^2\ell_0(w)$, with common zeros omitted. Outside this neighborhood $\ell_0(w)$ is bounded below by a positive constant, and the full-data divergence is at most $C\theta^2$ by the bounded tilt. This proves the same bound everywhere.

\paragraph{Four symbols.}
Group the vectors into orbits of $\tau$. Their masses agree under the two laws. On a pair $\{y,\tau y\}$ the conditional label distribution changes from $(q+q')/2$ by $\theta g(y)(q-q')/2$, where $q,q'$ are the two label vectors. The new probabilities dominate half the old ones. Using $(a-b)^2/(a+b)\le2(\sqrt a-\sqrt b)^2$ and the projection difference $(w_1-w_2)(y_1-y_2)$, the conditional KL is at most $C\theta^2\Lambda^2\|w-u_0\|^2$. Singleton orbits contribute zero. Forgetting the orbit cannot increase divergence.

Set $B'=1$ for three symbols and $B'=\Lambda$ for four. By the chain rule the transcript KL is bounded by $C\theta^2(B')^2 D_T(0)$. For $N=B'\sqrt T$, either $D_T(0)\ge T/N$ or taking $\theta=c/\sqrt N$ for sufficiently small fixed $c$ makes KL at most $1/2$, since $(B')^2T/N\le N$. In the latter case the two action laws overlap by at least $1/2$ at every round. Integrating the sum of the two losses against their common mass costs at least $c'\theta^2$ by curvature and optimizer separation. This gives $\Omega(T/N)$.

For the logarithmic term, even a full vector has KL at most $C|\theta-\theta'|^2$ by the same bounded tilt. At round $t$ compare $\theta$ in a fixed smaller interval with $\theta+c/\sqrt t$ still in the original interval. Overlap of the two histories remains at least $1/2$. Integrating the two losses gives a lower bound $c'/t$ on the integral of the expected loss over the original interval, since each parameter is counted at most twice. Sum before taking the supremum. Finally the varying optimizer coordinate covers an interval of fixed length $l>0$. Some point of this interval is at distance at least $\min(l,1/M)/2$ from the grid. This gives $\Omega(T/M^2)$ by curvature. The maximum of the three bounds controls their sum up to a constant.

\subsection{Constructive Upper Bounds}\label{app:upper}
Write $H_0=\E YY^\top$. Its quadratic objective differs from $V$ by $\mu^2$ on the simplex. On any face containing the true optimum, let $v$ minimize the empirical quadratic with symmetric matrix $\widehat H$, and $E_0=\|\widehat H-H_0\|_{\rm op}$ on that face. Curvature, first-order optimality and empirical comparison give
\[
 \rho\|v-w_*\|^2\le V(v)-v_*
 \le(v-w_*)^\top(H_0-\widehat H)(v+w_*)\le2E_0\|v-w_*\|.
\]
For a displacement $a'$ obtained by rounding within the support of $v$, $(a')^\top\widehat H v=0$ by stationarity. Largest-remainder rounding on a denominator $M$ grid therefore costs at most $2E_0\|a'\|+d\|a'\|^2=O(E_0^2+M^{-2})$ extra. A global empirical minimizer exists even if the matrix is indefinite. Enumerate supports and compare feasible stationary values, solving linear equations on each face. Two stationary solutions on the same face have equal value by symmetry of the matrix. A minimum is stationary on its own support.

\paragraph{Three labels.}
Use \eqref{eq:code3} at each $e_i$ and $(e_i+e_j)/2$, $i<j$, for $\lfloor\sqrt T\rfloor$ draws per action. The expectation of $Q^2-1/4$ is $w^\top H_0 w$, so twice each midpoint average less half the sum of the two vertex averages estimates the cross entry. Bounded scores give $\E E_0^2=O_d(1/\sqrt T)$ by summing entry variances. Freeze the rounded solution for the rest. If the schedule does not fit, $T$ is bounded in terms of $d$ and one vertex suffices. At $M=1$ use a vertex throughout. This proves the upper bound in \eqref{eq:three}.

\paragraph{Four labels.}
Let $g_0$ be the least positive difference in absolute value between two entries in the same coordinate across $\mathcal S$, taking one if there are no such pairs. Put $K=\binom{|\mathcal S|}{2}$. Let $R_0$ be the smallest power of two at least $\max(32,d^2\max(1,K))$. Define the scale limit
\[
 \min\{M,\sqrt T,g_0\Lambda/10\}.
\]
If the minimum is at least $R_0$, take the largest power of two $R$ no larger than the minimum, so $R\ge R_0$. If the minimum is below $R_0$, a vertex suffices when $M$ or $\sqrt T$ is below $R_0$. Otherwise $\Lambda$ is bounded by a model constant and the ordinary $O(\sqrt T+T/M^2)$ vertex and midpoint strategy suffices.

\paragraph{A grid action separating every relevant pair.}
On a retained face $F$, keep the distinct restrictions of the candidates to $F$. Round the current minimizer $v$ within its support by largest remainders to a $1/R$ grid point $b_F$ and take a largest coordinate $p$. Consider
\[
 w=b_F+R^{-1}\sum_{i\in F\setminus\{p\}}t_i(e_i-e_p),
 \qquad 0\le t_i\le K,\quad t_i\text{ integral}.
\]
These actions are feasible because $(b_F)_p\ge1/d$ and $(d-1)K/R\le1/d$. Each is within $[d+2(d-1)K]/R$ of $v$ in $\ell_1$. For any distinct restricted vectors take their difference $\xi$. If its entries have one strict sign then $|w^\top\xi|\ge g_0$. Otherwise its range is at least $g_0$, so some $i\ne p$ satisfies $|\xi_i-\xi_p|\ge g_0/2$. Fix the other integers. At most one value of $t_i$ makes $|w^\top\xi|<g_0/(4R)$, since successive projections differ by at least $g_0/(2R)$. At most a fraction $K/(K+1)$ of choices fail for any pair by the union bound. Use the lexicographically first successful choice. Only the coordinates in $F$ must be distinguishable.

Choose $I,J$ uniformly and independently in $F$ before the draw. At each distinct projected value of a candidate $y$ prescribe $u=y_I y_J/8$, interpolate linearly and extend constantly at the ends. Its slope is at most $R/(2g_0)$. Lemma~\ref{le:channel} with scale $R/g_0$ fits the budget. The score $18A'$ is conditionally unbiased for $Y_IY_J$. Return the symmetric estimate $18|F|^2 A'(e_Ie_J^\top+e_Je_I^\top)/2$ on the face. It has bounded entries, mean $H_0|_F$ and squared operator error $O_d(1/n)$ in expectation when averaged over a block of $n$ fresh draws.

\paragraph{Face updates.}
Explore for $s=\lceil R\sqrt T\rceil$ draws in blocks of lengths $1,2,4,\ldots$, truncating the last. Start at the uniform vector on the full face. Hold the separating action fixed within a block and refresh $I,J$. At the end of a complete block minimize on the current face and compute
\[
 \widehat g=\widehat H v-\one(v^\top\widehat H v),\quad
 g_*=H_0 w_*-\one(w_*^\top H_0w_*),\quad
 r_n=C_d\sqrt{\log T/n},\quad \eta_n=(2+6d/\rho)r_n .
\]
Here vectors are restricted to the face. Delete coordinates with $\widehat g_i>\eta_n$ and use $v$ as the next center. The empirical gaps are nonnegative and zero on the support of $v$. Conditional Hoeffding bounds for the entries in $[-18d^2,18d^2]$, $\|\cdot\|_{\rm op}\le d\|\cdot\|_{\max}$ and a union bound give $E_0\le r_n$ in every complete block with probability at least $1-T^{-3}$, for example with $C_d=100d^3\sqrt{1+\log_2 d}$. On this event,
$\|\widehat g-g_*\|_\infty\le2E_0+3d\|v-w_*\|\le\eta_n$
as long as the face contains the optimum. Thus no positive optimal coordinate is lost, by induction.

The next displacement from $v$ has norm $O(1/R)$ and uses only retained coordinates. Its empirical linear term is at most $O(\eta_n/R)$ by subtracting the common multiplier. The true excess is $O(E_0^2+r_n/R+R^{-2})$. After the prefix, use the most recent complete minimizer rounded within its support on the $1/M$ grid. Its block has at least $s/4$ samples. Each complete block controls at most $2n$ following exploration rounds. Sum the unconditional second moments for the squared errors, charge at most $T$ on failure and include the initial constant cost. This gives
\[
 O\left(\log T+\sqrt{s\log T}/R+s/R^2+T/s+T/M^2\right)
 =O\left(\log T+\sqrt T/\Lambda+T/M^2\right).
\]
Use $2\sqrt{s\log T}/R\le\log T+s/R^2$ and $2\sqrt T/M\le1+T/M^2$. This is a statistical construction with exact real comparisons. The channel may need a knot for each candidate and constants depend on the least coordinate gap.
\subsection{Direct Products on a Three-Level Grid}\label{app:direct}

Here we verify the claim of Section~\ref{sec:direct}, including the eligibility of each estimator and each deletion. Fix $2\le d\le4$, $4096\le M\le\sqrt T$, $M$ a power of two, and $\Lambda\ge10M$. Use a known positive curvature bound $\rho$. For the numerical implementation take $\rho=1/4096$ for its gap test. The upper bound needs no permutation closure. Let $H=\E SS^\top/16$. Equal coordinate means imply $H=\Sigma+(\mu-1/2)^2\one\one^\top$. On each retained face all objectives, minimizers and population gaps therefore agree with those for $H_0$ up to an additive constant in objective value.

\paragraph{Separation in integer units.}
On a face of size $f$ round the current center to denominator $M$ as above. Designate a largest rounded coordinate as pivot. First try distributing up to eight of its units to the other coordinates in order of total transferred and then lexicographic order. Accept the first $a=Mw$ with $a^\top \xi\ne0$ for all nonzero $\xi\in\{-2,-1,0,1,2\}^f$. All ties in rounding and pivot selection favor earlier indices. A singleton needs no transfer.

If needed, round the same center to denominator $M/128$, express the result in $M$ units, and move $1,5,25$ units from the same pivot to the other coordinates in order, stopping after $f-1$ moves. There is enough mass since the pivot had at least $M/f$ fine units before coarse rounding and loses at most 129 units from changing grids. The new inner product with $\xi$ differs from a multiple of 128 by
$\sum_{j=1}^{f-1}5^{j-1}(\xi_j-\xi_p)$, with the nonpivot indices relabeled. Its magnitude as a correction is at most $4(1+5+25)=124$. If the inner product vanishes, this correction is zero. Reducing successively modulo five forces every digit to be zero. A constant vector orthogonal to a simplex weight vanishes. Thus the fallback also separates. Both rules have displacement $O_d(1/M)$ from the center. The retained projections of the cube have spacing at least $1/(4M)$. Off-face coordinates receive no weight and require no encoding.

\paragraph{An explicit scalar channel.}
The expected matrix entry is learned from $x$ alone. Set $t=x-1/2$, $a=15/16$, $b=1/16$, $L=a^2-b^2=7/8$. At each candidate $t=w^\top S/4$, hold $u=S_i S_j$ constant within $1/(16M)$, join adjacent plateaus linearly, taper from either extreme to zero at $|t|=17/64$ and set zero beyond. Hence $|u|\le1$ and $|u'|\le16M$ almost everywhere. With $\lambda=1/2$ (or $1/4$ for the weaker contrast) use
\begin{equation}\label{eq:dcode}
 r=(1/4+t^2-b^2)/L,\qquad l=(t-b\lambda u)/a,\qquad
 K=\tfrac12(r-l,1-r-\lambda u,1-r+\lambda u,r+l).
\end{equation}
On the four offsets $(-a,-b,b,a)$ about $1/2$ the first two centered raw moments are $al+b\lambda u=t$ and $b^2+Lr=1/4+t^2$. The signed inner indicator $A'$ has conditional expectation $\lambda u$. Thus $A'/(16\lambda)$ estimates the centered product and has absolute value at most $B=1/(16\lambda)$. The expectation is unchanged for any disturbance within the plateau, although the mean and variance in \eqref{eq:cal} refer to the actual scalar supplied to the worker.

For feasibility, on the central interval $r-|l|$ is bounded below by the value of $r(z)-(z+b/2)/a$ at $z=17/64$. Outside use the minimum of $r(z)-z/a$ at $z=L/(2a)$. Both exceed $.032$. On the central interval the two inner numerators are at least $.138$ and the larger at least $.638$. Outside both exceed $.433$. In units of $M$, absolute derivatives of outer numerators are at most $(1/L+(1+8bM)/a)/M<.61$, and those of inner numerators are at most $1/(LM)+8<8.04$, or $1/(LM)$ outside. Therefore
\[
 M^{-2}\|(\sqrt K)'\|^2
 \le \frac{.61^2}{4\cdot .032}
  +\frac{8.04^2}8(1/.138+1/.638)<75.
\]
The piecewise smooth square roots are absolutely continuous. In particular the construction remains within budget between knots.

\paragraph{Updates and safe deletion.}
Use a prefix of $s=\lceil M\sqrt T/4\rceil$ draws. As in the general proof, take doubling blocks, starting at the equal action before separation. Ignore incomplete blocks for fitting. With $m=f(f+1)/2$ and $n\ge m$ in a complete block, cycle through unordered pairs in lexicographic order, restarting at each block. Use the sample mean for each entry and reflect across the diagonal. For $n<m$ keep the center and face. Within a block the action is fixed and the matrix is newly estimated. No pooling across blocks is required.

Retain the previous gap test with $C_d$ as above. In addition, for any coordinate $i$ of zero fitted mass when $f>1$, compare row $i$ of $\widehat H$ with the average of all other retained rows. Delete if the difference exceeds $2\epsilon$ in \emph{every} column, with
\[
 \epsilon=B\sqrt{2\log(2d^2T^4)/\lfloor n/m\rfloor}.
\]
Use the latest complete minimizer as the new center and freeze after rounding it within its support, without transfers. All deletions are tested on the pre-update face. For fixed $i$ let $v_i$ be the probability vector uniform on the other indices. On the event of entrywise accuracy $\epsilon$, the test implies $(e_i-v_i)^\top H w>0$ for every weight $w$ on the face. If $w_i>0$, moving a little mass from $i$ to $v_i$ strictly decreases the true objective. Hence $i$ is absent from every true minimizer. This argument also justifies simultaneous deletions. The ordinary empirical gap test cannot delete a positive fitted coordinate.

\paragraph{Rate and implementation.}
Each entry has at least $n/(2m)$ independent observations, conditional on the past. Hoeffding and a union bound over entries and at most $T$ blocks give the preceding accuracy event with probability at least $1-T^{-3}$. On it $d\epsilon\le r_n$ since $B\le1/4$, $m\le d^2$, $d\le4$ and $T\ge4096^2$. Thus the gap argument applies on the same event. Also $\E\|\widehat H-H\|_{\rm op}^2=O_d(1/n)$ on each current face by the sum of entry variances. The few starting blocks cost $O_d(1)$. Repeating the displacement argument with $M$ in place of $R$ gives
\[
 D_T=O_{d,\rho}\left(\log T+\sqrt{s\log T}/M+s/M^2+T/s+T/M^2\right)
 =O_{d,\rho}\left(\log T+T/M^2\right),
\]
since $\sqrt T/M\le T/M^2$ here. This is the order of \eqref{eq:four} on the indicated resource range. Exact optimization is assumed in the proof. The numerical implementation enumerates supports using floating-point stationary solves. The reference spike study separately uses exact integer fits. The proof gives no dimension-uniform computational guarantee.

\section{Final MSE with a Prescribed Average}\label{app:pair}
We prove Lemma~\ref{le:post} and Theorem~\ref{th:independent}. The model has coordinate variance $(p_i-b^2)/16\ge15/1024$ and $z_*=-c/a$ is feasible. Under the sum constraint \eqref{eq:pair} and the balanced source give both directions. We henceforth impose $p_1p_2\le1/4$.

\subsection{A Binary Experiment Dominating Each Ternary Report}
In this subsection fix a single branch and use $\kappa=d_C\le1/512$ locally. Fix the history, action and fresh branch. Write $r=r_C$. For $c=\pm h$ put
\[
 p_\pm=\E_\pm(2X-1)^2=\{s(1+z^2)\pm2hz\}/8,\qquad
 \frac1{17}\le\frac1{32s}\le p_\pm\le\frac{s+h}{4}\le\frac16,\quad X=w^\top Y .
\]
The mean is $1/2$. Each label determines $1,2Q-1,(2Q-1)^2-1$ as three scores. Their expectations at point input $x$ are $1,2x-1,(2x-1)^2+4r(x)$. At $0,1/2,1$ the three targets are linearly independent since
$D=1+2r(0)+2r(1)-4r(1/2)\ge1-8\kappa>0$.
Thus there must be three labels and the score matrix is invertible. By matching all three scores, the marginal label law is a mixture of $K(1/2)$ and $\{K(0)+K(1)\}/2$, with respective weights $1-\beta_\pm,\beta_\pm$, where
\[
 \beta_\pm=\{p_\pm+4\E_\pm r(X)-4r(1/2)\}/D .
\]
For $\kappa\le1/512$ these weights obey $1/24\le\beta_\pm\le1/4$ by substituting the bounds on $p_\pm$. Only the two single-active events change mass under the swap, by $2h$ and $-2h$. Conditional signs are fair. Hence $|\E_+r-\E_-r|\le4h\kappa$ and
\[
 |\beta_+-\beta_-|\le (64/63)h(|z|/2+16\kappa).
\]
Observing the mixture indicator dominates observing the label. If the current mass on $+h$ is $q$, its predictive success probability is $\bar\beta=q\beta_++(1-q)\beta_-$. By Bayes' rule the expected squared change of the posterior mean of $c$ for this indicator is
\[
 \frac{4h^2q^2(1-q)^2(\beta_+-\beta_-)^2}{\bar\beta(1-\bar\beta)}
 \le \frac{36}{23}(64/63)^2 h^4(|z|+32\kappa)^2 .
\]
The factor is below $13/8$. Conditional expectation contracts the squared change when the indicator is hidden. Fresh public randomness by itself changes no posterior. This proves Lemma~\ref{le:post}.

\subsection{Turning a Posterior Bound into a Risk Gap}
First take $p=\infty$, $\kappa\le1/512$. Let $H=h^2$, $\psi=13/8$, $m_t$ the posterior mean before round $t$, $b_t=(\E z_t^2)^{1/2}$ and $Z=\sum b_t^2$, under the equal mixture. Orthogonal martingale increments and the triangle inequality in the direct sum of the $L^2$ spaces give
\[
 \|m_t\|_2\le\sqrt\psi H\left[\left(\sum_{i<t} b_i^2\right)^{1/2}+32\kappa\sqrt{t-1}\right].
\]
By Cauchy--Schwarz, $\sum_t b_t(\sum_{i<t}b_i^2)^{1/2}\le\sqrt{T\sum_{i<t}b_i^2 b_t^2}\le\sqrt{T/2}\,Z$, where the double sum runs over all earlier--later pairs. Also $\sum_t b_t\sqrt{t-1}\le T\sqrt{Z/2}$. Substitute $\E c z_t=\E m_t z_t$ in \eqref{eq:pair}, use $s-1/2=H/(s+1/2)$, and minimize the quadratic in $\sqrt Z$. For $D_* = s-\sqrt{2\psi}H\sqrt T>0$,
\[
 32G_3\ge \frac{TH}{s+1/2}-
 \frac{832 H^2\kappa^2 T^2}{D_*}.
\]
Indeed the mixture risk lower bounds the worst risk for each policy, and the bound after minimization is uniform. Choose
$H=\frac15\min\{T^{-1/2},(4096T\kappa^2)^{-1}\}$.
Then $h\le1/8$, $s+1/2<1.004$, $D_*\ge1/2-\sqrt{13/4}/5$ and $HT\kappa^2\le1/(5\cdot4096)$. The multiplier of $\min\{\sqrt T,(64\kappa)^{-2}\}$ is at least
\[
 \frac1{160}\left[\frac1{1.004}-\frac{832}{5\cdot4096(1/2-\sqrt{13/4}/5)}\right]>0.0044 .
\]
Both terms inside the minimum are at least 64 for $\kappa\le1/512$.

\paragraph{A common floor for every tolerance.}
Even give a learner all past vectors before each action, while retaining the prescribed average and the scalar rule on each new draw. Use $H=1/(512T)$ in the same pair. Conditional signs carry no parameter information. The per-draw KL of the two activation indicators is at most $(128/3)H$ by the chi-square bound since each Bernoulli denominator is at least $3/16$. Thus pre-action total variation is at most $1/\sqrt{24}$ by Pinsker's inequality. The posterior formula gives $\E |m_t|=h\,\mathrm{TV}$, hence $\E m_t^2\le H/\sqrt{24}$. Completing the square, the per-step contribution in \eqref{eq:pair} is at least $H/(s+1/2)-\E m_t^2/s\ge H/2$. This proves $G_j\ge1/32768$. For $p=\infty$ and $\kappa>1/512$ it also supplies the order lower bound in \eqref{eq:gap}, since $\kappa^{-2}$ is then bounded.

\subsection{Two Attainable Policies}
Use opposite contrasts $z=\pm\delta$, $\delta=2/M$, equally often in the first $n=T/4$ draws. Write $t=x-1/2$, $r=8|t|-1$. Set $u=\operatorname{clip}(r/\delta,-1,1)$ for $|r|\le1/4$, taper linearly to zero at $|r|=1/2$ and put zero beyond. Then $|u'|\le4M$ on smooth pieces and $u=0$ for $|t|>3/16$. When only the first coordinate is active, $r=z$. When only the second is active, $r=-z$. Otherwise $r\in\{-1,1,2\delta-1\}$ and $u=0$. Thus $\E u=2c\,\operatorname{sign}(z)$ for any bias $b$.

\paragraph{Four labels, no slack.}
Apply Lemma~\ref{le:channel}. The score $W=(9/8)\operatorname{sign}(z)A'$ has mean $c$ and second moment at most $(81/64)(1-63/143)=405/572$.

\paragraph{Three labels with slack.}
For $\kappa>0$ let $C$ be a fair public sign, $\gamma=16\kappa/9$. On offsets $-3/4,0,3/4$ about $1/2$ set the total outer mass to $P_o=16(1/4+t^2)/9+C\gamma u$ and the positive minus negative mass to $4t/3$. The mean is $x$ and the variance is $1/4+C\kappa u$. Here $\gamma\le1/4$. On $|t|\le3/16$,
$P_o-4|t|/3\ge4/9+16(3/16)^2/9-1/4-1/4=1/144$.
Outside, the unperturbed quadratic has minimum margin $7/36$. Each outer probability is at least $1/288$ and the middle probability at least $1/9$. Since $|P_o'|\le M+16/9$, the squared square-root speed is bounded by $36\{(P_o')^2+(4/3)^2\}+(9/4)(P_o')^2\le100M^2$. With $I_o$ the outer indicator, the score $W=\operatorname{sign}(z)C(I_o-1/2)/(2\gamma)$ has mean $c$ and second moment $1/(16\gamma^2)$ after integrating over the coin.

\paragraph{Freezing the action.}
Project $-2\bar W$ onto $[-1,1]$ and round randomly to adjacent contrast grid points, preserving the conditional mean. Freeze that action, using \eqref{eq:code3} for the remaining reports. Projection cannot increase distance to $z_*$ and rounding adds variance at most $1/T$. For $\E W^2\le B$, $\Var(-2\bar W)\le4B/n$. The initial action cost in \eqref{eq:pair} is $an\delta^2=a$. Completion of the square about $z_*$ bounds the full right side by
\[
 T\{a-1/2-3(1-a)c^2\}+a(7/4+12B).
\]
Under the product budget $s-1/2\le c^2$ and $s\le13/24$ since $p+1/(4p)$ increases on $[1/2,3/4]$. Thus the bracket is nonpositive. Four labels give $G_4\le(13/768)(7/4+12\cdot405/572)<0.174$. Three with the uniform cap yield $O(\kappa^{-2})$. Alternatively ignore the tolerance and use the vertex and midpoint upper bound of Appendix~\ref{app:design}, which does not require permutation closure, to get $G_3=O(\sqrt T)$. Choose the better bound in advance.

\subsection{Proof Under a Public Moment Budget}\label{app:public}
Use \eqref{eq:slack}, and set $\alpha=\min(p,2)$. The per-branch cap case above proves the stated numerical certificate for $p=\infty$. The expectation of the conditional variance remains $1/4$ given $x$ before the fresh branch is drawn, so \eqref{eq:pair} and the common floor still hold. We give bounds uniform in $p$.

Let $d_C=\sup_x|r_C(x)|$. For $d_C\le1/512$ use Lemma~\ref{le:post} conditionally with $d_C$ in place of $\kappa$. For larger errors, even observing both activation indicators yields expected squared posterior change at most $C_0 h^4$ for a numerical $C_0$. Indeed, for an observation with laws $P_\pm$ and prior mass $q$, this change equals $4h^2 q^2(1-q)^2\sum (P_+-P_-)^2/(qP_++(1-q)P_-)$. The four activation probabilities are bounded below by $1/16$ and each difference is at most $2h$. Conditional signs are ancillary. Since $\Pr(d_C>1/512)\le512^\alpha\kappa^\alpha$ and $\E d_C^\alpha\le\kappa^\alpha$, the conditional expected change before drawing $C$ is bounded by
\[
 C_1 h^4(z^2+\kappa^\alpha).
\]
For the small-error part use $d_C^2\le d_C^\alpha$. With $Z,H$ as above, orthogonality gives $\sum_t\E m_t^2\le C_1 H^2 T(Z+T\kappa^\alpha)$. Cauchy--Schwarz in \eqref{eq:pair} therefore gives the mixture lower bound
\[
 32G_3\ge\inf_{Z\ge0}\left\{TH/(s+1/2)+sZ-2\sqrt{C_1}H\sqrt{TZ(Z+T\kappa^\alpha)}\right\}.
\]
Take $H=c_0\min(T^{-1/2},1/(T\kappa^\alpha))$ for a sufficiently small numerical $c_0>0$. Using $\sqrt{Z(Z+D)}\le Z+\sqrt{ZD}$, the term proportional to $Z$ costs at most $Z/4$. The remaining cost is at most $Z/4+4C_1H^2T^2\kappa^\alpha$. Taking $4C_1c_0\le1/4$ and $c_0\le1/5$ leaves at least $TH/2$. This proves the required order lower bound.

At $\kappa=0$ use the exact policy. For $p\ge2$ the former bounded construction works unchanged. For $1\le p<2$ choose a public active branch independently with probability $v=(\kappa/\kappa_0)^p$, $\kappa_0=9/64$, when $\kappa>0$. In it use the fair sign construction at $\kappa_0$ and divide $W$ by $v$. Otherwise use the exact ternary code and a zero learning statistic. The prescribed estimate still averages every $Q$. The centered variance perturbation integrates to zero for each $x$ and the $p$th moment of $d_C$ is at most $\kappa^p$. The learning score has mean $c$ and second moment $O(1/v)$, giving the matching upper bound together with the tolerance-free policy.
\section{Risk When the Labels Can Be Reused}\label{app:reader}
\subsection{Four Labels Support Two Readers}

Write $y=2x-1$ for normalized input and $R=2Q-1$ for normalized reconstruction. Use the four ordered values $(3/2,-3/2,1/2,-1/2)$ for $R$. Put $p=3/8+y^2/2$ and use the probabilities
\[
 K_x=\tfrac12(p+u,p-u,1-p+v,1-p-v),\qquad v=2y-3u .
\]
This gives $\E[R\mid y]=y$ and $\E[R^2\mid y]=1+y^2$ identically. Define $H$ on the same labels by $(1,-1,-1,1)$, so $\E[H\mid y]=u-v$. For $|y|\le1/2$ take $u=5y/4-y^3$. On $[1/2,1]$ put $v=-(1-p)$ and $u=(2y-v)/3$. Extend by odd symmetry. The pieces agree at the joins.

\paragraph{Feasibility over the full calibration interval.}
In the central region each probability equals $(1/2+\delta y)^2 F/2$, where $F=a-\delta b y$. In order, $(a,b)$ is $(3/2,1)$ for the first two entries and $(5/2,3)$ for the last two, with $\delta=1,-1,-1,1$. Thus $F\ge1$. The squared norm of the derivative of $\sqrt{K_x}$ with respect to $x$ is $\sum_i(\partial_y K_i)^2/K_i$ away from zeros. Each summand is
\[
 2\{F-b(1/2+\delta y)/2\}^2/F\le2F,
\]
since $0\le b(1/2+\delta y)\le4F$. Their sum is at most 16. In the positive outer region the second entry is $(y-1/2)^2/3$, contributing $4/3$, the third is zero and the last contributes $y^2/(1-p)\le8$. The first is $p-(y-1/2)^2/3\ge1/2$ with derivative at most $2/3$ in $y$. Reflection covers the other side. Split at the joins to bound differences of the continuous square roots. Hence $\Lambda=4$ suffices for this construction.

\paragraph{Two uses of the symbol.}
Choose the first vertex at every draw. For a clean three-level input $y\in\{-1/2,0,1/2\}$, $\E[H\mid y]=3y-4y^3=2y$. Put $A=\sqrt T/(1+\sqrt T)$ and $\Delta=\mu-1/2$. The statistic $\widehat\mu=1/2+A\bar H/4$ satisfies
\[
 T\E(\widehat\mu-\mu)^2=A^2(1/16-\Delta^2)+T(1-A)^2\Delta^2=A^2/16 .
\]
The identity uses independent signs of common mean $4\Delta$. This proves an upper bound, with no claim that this shrinkage rule is exactly minimax at finite $T$.

\subsection{A Family Attaining the Relevant Extremes}
For any source let $S=4Y-2\one$, so $S_i\in[-1,1]$ and $\E S_i=4\mu-2$. For $i\ne j$, curvature gives
\[
 1/(2d)\le\E(S_i-S_j)^2\le 2\E[(1-S_i)+(1-S_j)] .
\]
The upper bound uses $|S_i-S_j|\le2$. Reflecting also gives $|4\mu-2|\le B_d$. At the positive endpoint take all signs positive, except with probability $1/16$ flip one uniformly selected coordinate. Mix this law with its reflection, with probabilities $(1+\theta)/2,(1-\theta)/2$, $-1<\theta<1$. The common mean is $\mu=1/2+B_d\theta/4$. On unit tangents the sign second moment is $4/(16d)$, giving curvature exactly $\rho$. For $y=2w^\top Y-1$,
\[
 \E y=B_d\theta/2,\qquad r_w^2:=\E y^2=1/4-4\rho(1-\|w\|^2)\ge r_M^2.
\]
Indeed the pairwise squared differences attain their lower bound. For any member of $\cC$, $\E y^2\le 1/4-4\rho(1-\|w\|^2)$, by expanding the square as the weighted sum of coordinate squares less the weighted pairwise differences. In particular at a balanced action $r_M^2$ is the worst second moment. It follows also that $B_d/2\le r_w$ by taking $\theta\to1$.

\subsection{Information in an Arbitrary Ternary Transcript}
For a fixed history, action and public randomness put $t=y/L$, $r=r_w/L$, $z=B_d\theta/(2r_w)$. Thus $0<r\le1$, $|z|\le|\theta|$, $\E t=rz$ and $\E t^2=r^2$ on the preceding family. By Proposition~\ref{pr:id}, a label probability is a nonnegative quadratic $f(t)$ on $[-1,1]$. It admits the representation
\[
 f(t)=(u+vt)^2+s(1-t^2),\quad s\ge0 .
\]
For a strictly positive quadratic join the opposite signed endpoint square roots by a line. The difference of the quadratic and the squared line vanishes at both ends, and is positive at the interior zero of the line. For the general case apply this argument to $f+\epsilon$ and take limits of the endpoint coefficients and the constant remainder. Normalization gives $\sum_i(u_i^2+v_i^2)=1$ and $\sum_i u_i v_i=0$.

The marginal label probability and its derivative in $\theta$ are
\[
 p=u^2+r^2v^2+2rzuv+s(1-r^2),\qquad p'=B_d uv/L .
\]
The following identity retains the dependence on the radius of the required interval.
\[
 (u^2+r^2v^2+2rzuv)(u^2+v^2-2zuv)
 -(1+r)^2(1-z^2)u^2v^2
 =[u^2-rv^2+(r-1)zuv]^2 .
\]
The second factor on the left is nonnegative. Replace the first by $p$, divide for positive $p$ and sum. Zeros have $u=v=0$ and zero derivative, including the possible $r=1$ case. Thus
\[
 \sum_i\frac{(p_i')^2}{p_i}
 \le\frac{B_d^2}{(L+r_w)^2(1-z^2)}
 \le\frac{B_d^2}{(L+r_M)^2(1-\theta^2)} .
\]
All public seeds may be conditioned upon. At a fixed finite label history the actions and channels are parameter independent. The score increments have conditional mean zero, so their cross terms vanish. With $g=1-\theta^2$ the full score $S_T$ has second moment at most $K^2/g$, $K=B_d\sqrt T/(L+r_M)$.

\paragraph{A weighted van Trees argument.}
Following the Bayesian information inequality approach \citep{gill34}, take prior density $f_0\propto g^{K/2-1}$. It is integrable, $gf_0$ vanishes at the endpoints and $(gf_0)'=-K\theta f_0$. Integrating this derivative against $\theta$ gives $\E g=K/(K+1)$ and $\E\theta^2=1/(K+1)$. Clip the estimate to the parameter range, which can only reduce risk. Integration by parts against the joint density gives
\[
 \E[(\widehat\mu-\mu)(g S_T-K\theta)]=\frac{B_d}{4}\frac K{K+1},\qquad
 \E(g S_T-K\theta)^2\le K^2\E g+K^2\E\theta^2=K^2 .
\]
For fixed seeds the history sum is finite with polynomial likelihoods. The displayed second moment gives integrability on averaging over the seeds. By Cauchy--Schwarz, $W_3^{\rd}(L)\ge TB_d^2/[16(1+K)^2]$. Combining with the upper bound gives \eqref{eq:ratio}. Use $B_d\ge15/16$, $r_M\ge\sqrt{15}/8$ and monotonicity of $(16/15+k/(1+\sqrt{15}/8))/(1+k)$ for the numerical statements.

\paragraph{Optional inspections.}
Condition on the pre-action history, public randomness and current label. On the sign family every full-vector score before conditioning lies between $-1/(1-\theta)$ and $1/(1+\theta)$, since the source mixes two fixed laws with weights $(1\pm\theta)/2$. The channel likelihood conditional on the vector is parameter independent. The score for revealing a vector after its label therefore subtracts the conditional mean from a variable of range at most $2/g$. Its conditional variance is at most $1/g^2$. The decision itself is predictable given this information. Orthogonality and the pathwise cap add at most $m$ to the second moment of $gS_T-K\theta$, while the integrated derivative identity is unchanged. This multiplies the ratio bound by $1+m/K^2$. At $T=64$, $L=1$, $m=16$ the factor is at most $1.64$ since $r_M\le1/2$.

\subsection{Attainability and Two Ways to Remove the Separation}
\paragraph{Proof of Corollary~\ref{co:limit}.}
Fix $w_b$, put $r=r_M/L$, and on $|t|\le1$ use
\[
 K_\pm(t)=\frac{(\sqrt r\pm t)^2}{2(1+r)},\qquad K_0(t)=\frac{1-t^2}{1+r}.
\]
Extend by clipping $t$ and mix the three probabilities with the uniform vector at weight $\epsilon>0$. The difference of the two signed probabilities identifies the first moment, the middle probability the second, even after mixing for $\epsilon<1$. Each probability is Lipschitz and at least $\epsilon/3$, so the square-root sensitivity is $O(1/\sqrt\epsilon)$ with fixed $L,r$. Take $\epsilon\downarrow0$ sufficiently slowly for the growing budget. Give the signed labels scores $\pm L(1+r)/(4\sqrt r(1-\epsilon))$, with score zero otherwise. The score estimates $\mu-1/2$ in expectation. Since $\E t^2\le r^2$, its second moment is at most $L^2(1+r)^2/16+O(\epsilon)$. Average the scores and add $1/2$. This matches the lower limit.

At $M=1$ every exact observation on the sign family is a fresh sign with mean $B_d\theta$, irrespective of the vertex. Any transcript can be simulated from these signs. Conversely, the four-label sign $H$ above implements this experiment on the entire class, with mean ranging over $[-B_d,B_d]$. Hence $W_4$ equals $T/16$ times the minimax squared error for estimating a sign mean on that interval. An exact sign has information $B_d^2/(1-B_d^2\theta^2)\le B_d^2/g$. Repeating the weighted bound with $K=B_d\sqrt T$ gives the limit $1/16$ even for unrestricted vertex observations. Now $r_M=1/2$, yielding both ratios.

\paragraph{Replacing exact recording variance by a ceiling.}
Keep $\E[Q\mid x]=x$ but allow $\Var(Q\mid x)\le1/4$ on the entire interval. Here is a ternary rule achieving the same vertex limit as four labels. In normalized units $R=2Q-1$ take values $(b,-a,a)$, $a=11/10$, $b=1/(2\eta)$, $19/20\le\eta<1$. For $|y|\le1/2$ take $\beta=1/2+\eta y$ and probabilities
\[
 \left(\beta,\ (1-\beta)(a+b)/(2a),\ (1-\beta)(a-b)/(2a)\right).
\]
On each exterior interval interpolate linearly to the endpoint $y=\pm1$ law with $\beta=1/40$ and last two masses $[a(1-\beta)\mp(y-b\beta)]/(2a)$, respectively. These laws have mean $y$, probabilities bounded below by a positive constant times $1-\eta$, and sensitivity $O((1-\eta)^{-1/2})$. The central variance is at most
$\max_y\{b^2+(1/2-\eta y)(a^2-b^2)-y^2\}=(3/(8\eta)+\eta a^2/2)^2\le(0.98)^2<1$.
Outside, it is at most $a^2-1/4<1$. At a vertex the sign that is positive only on the first label has conditional mean $2\eta y$. Dividing the earlier sign score by $\eta$ gives scaled risk $A^2/(16\eta^2)$. Let $\eta\uparrow1$ slowly. Together with the exact-sign lower bound this proves the claim under a ceiling. On the central interval all three probabilities are affine, so the label distribution cannot identify arbitrary input variance.
\section{Reproducing the Numerical Comparisons}\label{app:checks}
Paths beginning with \texttt{repro/} refer to the author's separate reproducibility archive. The archive is not part of this preprint.

\paragraph{Finite sums for the independent pair.}
For the top of Table~\ref{tab:effects}, write $W=(9/8)\xi$, $\xi\in\{-1,0,1\}$. For $b=0$ and either initial contrast $z$, put
\[
 q_z=\Pr(\xi=0)=\{63+8[s(1+z^2)+2cz]\}/143,\qquad
 \Pr(\xi=\pm1)=(1-q_z)/2\pm4c/9.
\]
The two contrast signs have the same score mean but generally different outer masses. Convolve 512 copies of each distribution. For each possible sum $i$, set $z'=\operatorname{clip}(-9i/(4n),-1,1)$ and $\ell=2\lfloor M z'/2\rfloor/M$. Evaluate $32V$ using $z'$ for its linear term and $(z')^2+(z'-\ell)(\ell+2/M-z')$ for the squared contrast. Average this cost with the prefix cost using weights $3/4,1/4$ respectively, dividing by 32, and add $1/4$ to get $T$ times MSE. The script \texttt{repro/risks.py} checks rational one-step probabilities against all nine source outcomes and evaluates both polynomial squaring and sequential convolution in double precision. It also checks the swapped pair.

\paragraph{Separate simulation protocol.}
Write $Y=\one/2+S/4$. For $d=3$, coordinates of $S$ are independent, active with probabilities $r_i/4$ and otherwise zero, with independent fair signs when active. For $d=4$ choose $J$ among the first three with probabilities proportional to $r_i$ and take $S=\pm(e_J+e_4)$ with a fair sign. Use triples $r=123,234$ for validation and $124,134$ for testing, with each digit one coefficient. Independently add a fresh fair shift $\pm h/65536$ to the projection, $h=0,1$. The continuous minimum variance before the shift is $(a\sum_i 1/r_i)^{-1}$ with $a=64$ or $16\sum r_i$ respectively. Indeed on the first three coordinates variances are proportional to the digits and the fourth coordinate in the second model adds a nonnegative weight to every active component, so moving its weight to the first three cannot hurt. For losses $D_3,D_4$ of two particular policies the saving fraction is
\[
 (D_3-D_4)/\{T(v_*+1/4+(h/65536)^2)+D_3\}.
\]

\paragraph{Probe channels.}
Write $z=x-1/2$, $s=1/4+z^2$. M3, M4 and T4 use radii $(a,b)=(3/4,0),(3/4,3/8),(23/32,31/64)$ respectively. Draw radius $a$ with probability $(s-b^2)/(a^2-b^2)$ and $b$ otherwise. At radius $t$ return $1/2\pm t$ with probabilities $(1\pm tz/s)/2$, merging coincident labels. The squared radius less $1/4$ estimates $z^2$. S3 uses offsets $(-29,11,29)/40$ with the unique probabilities solving \eqref{eq:cal}. For offset $q_i$ with remaining offsets $q_j,q_k$, these are $(s-z(q_j+q_k)+q_jq_k)/((q_i-q_j)(q_i-q_k))$. S3 uses $(261/400)\ind_{\{q_i=29/40\}}-81/1600$, of mean $z^2+9z/20$ conditional on $x$. The linear term vanishes on averaging over these centered test sources. Each probe fits the quadratic by polarization and rounds the same way. Thus gains depend on the statistic and the allocation as well as the alphabet.

\paragraph{Adaptive comparison P4.}
At a doubling block, round the previous fit to base $b$ with denominator $M/32$ (initially round equal weights). Hold only the base fixed within the block. At each round redraw $I,J$ independently uniformly and $P$ independently from $b$. Use $w=b+(e_I+5e_J-6e_P)/M$. The number $4M(x-1/2)$ before the shift has residue $(S_I-S_P)+5(S_J-S_P)$ modulo 32, identifying both differences in $[-2,2]$. Subtract the offsets to recover $a=b^\top Y$ at each knot. Put $G_i=a+Y_i-Y_P$ and $u=16(G_I-1/2)(G_J-1/2)/9$. Keep $u$ constant within $1/(16M)$ of the knot, join linearly and extend constantly. This fixes a scalar channel before the draw. With $r=(400z^2+64)/325$ and $c=4z/5$, the offsets and probabilities are
\[
 (-19,-6,6,19)/20,\qquad (r-c,1-r-c,1-r+c,r+c)/2+u(-6,19,-19,6)/500 .
\]
The perturbation annihilates both moments and normalization. Direct substitution gives minimum probability at least $63/6500$ and the square-root speed is at most $(3/2+16M\sqrt{794}/500)/(2\sqrt{63/6500})<10M$. For $A=(-1,1,-1,1)$ the signed score $45A/8$ estimates the product of centered $G$ values. Averaging over $P$ adds only a common scalar to each fitted entry. Specifically, for $c_b=b^\top\operatorname{diag}(\Sigma)-b^\top\Sigma b$ the probability of a positive score given $I,J,b$ is $1/2+(4/45)(\Sigma_{IJ}+c_b)$. The simulation integrates out this pivot and uses the expected block loss given the base. It charges the final incomplete block without updating. The conservative deletion threshold exceeds all possible gaps at these horizons.

\paragraph{Tuning and uncertainty.}
For each $(d,T)$ minimize mean design loss across four validation settings with 128 histories each. Probe budgets per vertex and midpoint are $2^j\sqrt T$ and adaptive prefixes $2^jT/32$, $j=0,\ldots,5$. The best probe among both codebooks per alphabet was S3 or T4 respectively in each group. The local lock predates these tests, not all exploratory work. Test keys distinguish phase, dimension, horizon, law, shift, method and setting. For each of 48 contrasts use the difference of means plus or minus $\Phi^{-1}(1-.05/96)$ times the quadrature sum of Monte Carlo standard errors. The intervals are normal approximations for design differences, conditional on the choices and laws. They do not cover selection of source families. The files in \texttt{repro/fair/records} retain all validation results, choices, test summaries and counts, including adverse results. The replay script \texttt{repro/fair/audit.py} uses the stored counts, not new draws.

\paragraph{Follow-up with new scores.}
After seeing these outcomes we reused all 16 settings with locked budgets and 96 fresh histories per method and setting. S3c used $(Q-1/2)^2-1/4+(Q-1/2)/4$ on the same counts as S3. P4c uses the protected centered product $u=16(G_I-1/2)(G_J-1/2)/9$ at the knots and the same plateau interpolation as P4. Write $a=15/16$, $b_0=1/16$, $y=x-1/2$, $r=(1/4+y^2-b_0^2)/(a^2-b_0^2)$ and $\ell=(y-b_0u/4)/a$. Use reconstruction offsets $(-a,-b_0,b_0,a)$ from $1/2$ with probabilities
\[
 \left((r-\ell)/2,\ (1-r)/2-u/8,\ (1-r)/2+u/8,\ (r+\ell)/2\right).
\]
These sum to one with first two moments about $1/2$ equal to $a\ell+b_0u/4=y$ and $b_0^2+(a^2-b_0^2)r=1/4+y^2$. For $|y|\le1/2$, $|u|\le1$, minimizing $(r-(|y|+b_0/4)/a)/2$ and $(1-r)/2-1/8$ gives lower bounds $113/14400$ and $41/448$ respectively. With $|u'|\le16M$, the absolute derivatives of outer and inner probabilities are at most $(8/7+16/15)/2+2M/15$ and $4/7+2M$. Substitution in $\sum_i (K_i')^2/(4K_i)$ bounds the square-root speed by $4.904M$ for $M\ge32$. Integration on the smooth pieces gives the required global bound.

Read labels $A'=(0,-1,1,0)$. Then $\E[A'\mid x]=u/4$. At the allowed shifts $9A'/4$ estimates the same product as $45A/8$. Its conditional second moment is at most $(9/4)^2(23/32)$, or $11.5\%$ of $(45/8)^2$, before matrix placement. For 64 contrasts we used the paired standard error for S3c versus S3 and quadrature for independent arms, with critical value $\Phi^{-1}(1-.05/128)$. All 16 intervals favored P4c over P4 and all 16 favored T4 over S3c. S3c improved all means over S3 but only four intervals excluded zero. For P4c versus M3, seven short and eight long intervals excluded zero. The P4c versus T4 comparison is descriptive. The follow-up archive is in \texttt{repro/scores}.
\section{From the Proof to the Measured Algorithms}\label{app:experiments}
\subsection{Policy Correspondence and Test Design}

\begin{table}[H]
\centering\small
\caption{\textbf{Which algorithm does each experiment run?} L4 follows Appendix~\ref{app:upper}. The direct specialization is proved in Appendix~\ref{app:direct}. An ordered pair in the pivot methods is augmented by a random pivot. Here $A'$ denotes the signed inner indicator.}\label{tab:map}
\begin{tabular*}{\linewidth}{@{\extracolsep{\fill}}lp{.223\linewidth}p{.268\linewidth}p{.32\linewidth}@{}}
\toprule
Policy & Projection & Estimated quantity & Update and deletion\\
\midrule
L3 & vertices and midpoints & raw second moments & one fit after $\lfloor\sqrt T\rfloor$ draws per point\\
L4 & lexicographic separation & $18A'$ for one random ordered entry of $H_0$ & latest complete block, original gap test\\
P4 & per-round pivot transfers & $45A/8$ for surrogate products & latest block, conservative test inactive\\
P4c & same pivot transfers & $9A'/4$ for the same target & same schedule and test as P4\\
D4 & one separating action per block & $A'/8$ for each centered entry in turn & latest eligible block, gap and dominance tests\\
Fixed & initial D4 action held fixed & same direct scores as D4 & pool prefix once, no deletion\\
\bottomrule
\end{tabular*}
\end{table}

The policies in Table~\ref{tab:map} differ even at the same budget. On the entire ternary cube, $R_0=4096$ for $d=3$ and $65536$ for $d=4$. At $M=4096$, $\Lambda=40960$ and $g_0=1/4$, the generic construction has scale limit at most 1024. It would take a fallback. P4 is not an empirical execution of that branch. D4 replaces the sufficient separation argument with a certificate on the actual grid. The confidence thresholds in L4 are also conservative. We separate a test of the proof from a test of a lower-variance implementation.

We locked the plans and simulation scripts locally before drawing the respective samples. We document one implementation correction below. These are reproducibility checks, not public registrations. The original settings informed the design of the new methods. Simulated horizons count decisions in the model. We draw sufficient categorical counts, integrating out unused label details and frozen observations. No timings at these horizons are claimed. We store paths or counts with budgets and seeds for replay. No algorithm receives $v_*$, $P$, latent vectors or the loss.

\subsection{Running the Reference Construction and Holding the Channel Fixed}
For Table~\ref{tab:bridge}, take $\Pr(J=i)=2i/[d(d+1)]$, $1\le i\le d$, and the sign independent. The permutation-closed class with probabilities at least $1/(4d)$ satisfies $\rho=1/(64d)$. Its support has $2d$ points. Thus $g_0=1/4$ and $R_0$ is 256 or 512. For $M=\sqrt T$, $\Lambda=10M$, the resulting $R=M/4$ gives $s=T/4$. On any face it suffices to require positive distinct numerators on retained indices. The projected knots are $1/2\pm w_i/4$, with a possible midpoint when an index was removed. The reference code checks agreement of this lexicographic search with enumeration, samples ordered pair and label jointly, fits by integer arithmetic and uses the original threshold. The smallest threshold exceeds 3051 while the largest possible empirical gap is at most $36d^2\le576$. Every coordinate here has positive optimal weight.

Table~\ref{tab:se} includes a follow-up comparison designed after the initial results, with 128 new histories per cell. D4 was given the enclosing cube. Fixed uses the same direct channel and a single fit at the end of $T/4$ draws at the first separating action. Short uses $32\sqrt T$ such draws. A balanced control rounds equal weights and never changes them. These are specific alternatives, not the best possible static designs. The first run of this supplementary script stopped at an integer grid assertion because an imported default retained denominator 4096 when $M$ changed. We passed the current denominator explicitly and restarted from the original seeds without changing any method, test cell or setting. The original comparison uses only 4096 and is unaffected.

\begin{table}[H]
\centering\small
\caption{\textbf{Precision and controls for the single-spike experiment.} Standard errors (SE) for Table~\ref{tab:bridge}, followed by mean design loss for Short (SE in parentheses) and the deterministic loss for Balanced. These summaries do not establish statistically significant rankings.}\label{tab:se}
\begin{tabular}{@{}crrrrrr@{}}
\toprule
$(d,\log_2 T)$ & L3 SE & L4 SE & Fixed SE & D4 SE & Short & Balanced\\
\midrule
$(3,24)$ & 12\,186 & 14\,139 & .49 & 1.65 & 446 (24) & 21\,155\\
$(3,32)$ & 556\,073 & 65\,781 & .62 & 1.99 & 7\,252 (395) & 5\,422\,483\\
$(4,24)$ & 7\,563 & 13\,058 & 1.58 & 4.66 & 1\,023 (105) & 15\,204\\
$(4,32)$ & 842\,240 & 374\,406 & 1.30 & 5.39 & 15\,095 (992) & 3\,892\,314\\
\bottomrule
\end{tabular}
\end{table}

\subsection{Fresh Histories on Original and Additional Laws}\label{app:fresh}
Table~\ref{tab:fresh} uses the original test laws in Appendix~\ref{app:checks}. The additional mixed source draws independent fair-signed activities with probabilities $(.35,.65,.90,.45)$ truncated to $d$ with probability $3/4$. Otherwise $S$ equals $\pm(e_1+e_2)$ equiprobably. The balanced control has independent fair-signed activities with probabilities $1/2$. Both are crossed with both dimensions, horizons and shifts. We did not tune on the two new laws. They test different structures on the same grid. All these laws have tangent curvature exceeding $1/4096$. In the four-coordinate original family, for a tangent direction $h$ the variance is at least $\min_i p_i\sum_{i\le3}(h_i+h_4)^2/16$ with $p_i=r_i/\sum r_i$. The sum is $\|h\|^2$ by tangency. The other lower bounds follow from the diagonal component of each covariance.

\paragraph{Generation and decisions.}
For each complete D4 block of size $n$ with $m$ pairs, each pair gets either $\lfloor n/m\rfloor$ or $\lceil n/m\rceil$ draws. The first $n\bmod m$ pairs get the extras. Let $\sigma^2$ be the common scalar shift variance. In this study $\mu=1/2$, so $H=\Sigma$. Conditional on the action and requested entry, the signed inner label in \eqref{eq:dcode} has masses
\[
 \Pr(A'=\pm1)=\tfrac12\big(23/32-(8/7)(V(w)+\sigma^2)\ \pm16\lambda H_{ij}\big).
\]
The remaining mass is assigned to zero. This is obtained by averaging the four probabilities, with the plateau preserving $u$ under the shift. The simulator draws the three counts by conditional binomials. Only signed counts enter the fit. The independent node audit checks the complete scalar kernel with rational arithmetic, including 9,468 knot and perturbation cases and 200 marginalized probabilities. The decision audit reconstructs costs and contrasts from records independently of the generator. Moment probes retain the earlier validation choices. P4 and P4c use $T/2$ learning draws. Each reported loss charges the realized action or, for the randomized pivot, its conditional expectation at the chosen base. These costs have the same expectation as the integrated risk decomposition. The ternary centered probe S3c uses its original score in Appendix~\ref{app:checks}.

\paragraph{Uncertainty.}
For the $32\times9$ contrasts with D4, we used the normal critical value $\Phi^{-1}(1-.05/(2\cdot288))=3.75461$. We combined independent arms' standard errors in quadrature for mean design loss differences. All~160~comparisons with M3, S3c, T4, P4 and P4c favor D4 at this cutoff. The correction is conservative in its family size for these comparisons and the normal approximation is conditional on the specified laws and earlier selection. It does not cover ratios, source selection, external data or new methods selected after the study. Every individual comparison is recorded in \texttt{repro/direct/records}. The rounded equal plan is deterministic. D4 beats it in all 24 unbalanced settings and loses in the eight balanced ones. For D4 versus T4 the design ratios on mixed and balanced controls are $.00675$--$.03722$ and $.00855$--$.04255$, respectively.

\paragraph{What explains the improvement?}
With D4's transfer, schedule and pair selection fixed, halving the signed inner contrast doubles the magnitude bound and quadruples its second moment at a fixed input and action. The confidence radius also doubles. D4's loss is $.218$--$.308$ times this variant's on the original settings. Changing only the prefix to $T/2$ improves mean loss for all the long settings, in part because the last complete block is larger. Thus D4 should not be read as an optimized allocation. P4c and D4 differ in more than score scale. Direct separation, stratification and the prefix change together. The experiments do not isolate a causal effect of switching the number of labels.

\subsection{Does Removing a Coordinate Ever Matter?}\label{app:remove}
In the original four-dimensional laws, moving weight from coordinate four to a uniform mixture of the first three lowers variance. In fact the difference between row four and their average equals two thirds of row four, positive in every entry. The exact optimum excludes that coordinate. The dominance test fired in $1,3,0,0$ of 128 short histories, in order $124$ clean, $124$ shifted, $134$ clean, $134$ shifted. All 128 histories per corresponding long setting removed it. Across the 4096 primary D4 histories no coordinate of positive optimal weight was lost.

The primary no-deletion comparison shared a random stream with D4. Regrouping paths by surviving face can couple distinct paired paths after deletion, so we do not use its paired standard errors for inference. A post hoc rerun used independent streams with 128 new histories per arm for each long boundary setting. Figure~\ref{fig:del} uses a separate four-comparison normal Bonferroni family with critical value $\Phi^{-1}(1-.05/8)$. Selection of this follow-up and the specific source class limit interpretation.

\paragraph{Checking the original gap test.}
Independently use the two-dimensional support $\one/2\pm(1/8,1/2)$ and its swap. At each orientation take a fair sign. All mixtures have tangent curvature $9/128$. At either extreme the inactive vertex gap is $3/64$. The equal mixture has both coordinates active. With $M=\sqrt T$, $\Lambda=20M$, we have $R=M/2$ and $s=T/2$. The literal rule deletes in zero of 64 endpoint histories at $T=2^{32}$ and 64 of 64 at $2^{52}$, at the last complete block $n=2^{50}$. Those counts were drawn from the categorical laws in double precision with integer counts and rational fits. The latter horizon is solely an execution stress test.

At $T=2^{32}$ we also tried a two-dimensional certificate. At each empirical vertex $i$ delete $j$ when $\widehat H_{ij}-\widehat H_{ii}>72\sqrt{2\log(2LT^3)/n}$ with $L=\log_2T-1$ full blocks. Each single ordered-pair contribution to this difference lies in $[-72,72]$. The one-sided Hoeffding bound and a union bound over two vertices and all blocks give error probability at most $T^{-3}$. A positive population gap implies that vertex is the unique minimizer by convexity. The sharper rule deleted correctly in 64 of 64 endpoint histories. All three tests retained both coordinates in their 32 symmetric controls. At the smaller horizon the two rules gave identical design costs on paired seeds because the vertex already separates all four candidates. Executing a deletion need not improve the action.
\section{A Sharp Comparison with Two Extra Scoring Points}\label{app:front}

This example isolates the range issue in Proposition~\ref{pr:id} without changing any weight-learning result. Here the reader may use two arbitrary corrected scores, as opposed to the prescribed average. Let $y=2x-1$. On a declared menu of four points $y\in\{-1,-r,r,1\}$ require the two scores $f_b(y)=(x-b)^2$ for $b=0,1$. These span the same space as $x,x^2$ together with the constant. A fresh public branch $C$ is selected after each history but before the current independent draw. The per-branch error is
\[
 e(K)=\min_{s_0,s_1}\max_{b,y}\big|s_b^\top K((1+y)/2)-f_b(y)\big|.
\]
Allow $\E_C e(K_C)\le\delta$ conditional on every history. Only $y=\pm r$ occur, with unknown common mixing probability. After each label, an optional binary outcome $B$ may be seen. Take the worst case over arbitrary conditional outcome laws for i.i.d.\ pairs. Write $R_j$ for minimax MSE for $\E X$ with $j$ labels, arbitrary terminal estimators and no auxiliary messages. Let~$F_T(q)$ be minimax MSE for the mean of a sign with $T$ independent signs each revealed independently with probability $q$, otherwise erased.

\begin{theorem}[Exact cost of two extra calibration points]\label{th:erase}
For $0<r<1$, $\Lambda\ge\max\{10,\pi/\min(1-r,2r)\}$, and $T\ge1$, let
\begin{equation}\label{eq:retention}
 q=\min\{1,r+8\delta/(1+r)\}.
\end{equation}
Then $R_3=r^2 F_T(q)/4$, $R_4=r^2 F_T(1)/4$ and $F_T(1)=(1+\sqrt T)^{-2}$. Four labels strictly improve worst risk exactly when $\delta<(1-r^2)/8$. If only the two sampled inputs require calibration, two labels can name them.
\end{theorem}

\subsection{The Four-Input Experiment}
We prove Theorem~\ref{th:erase}. The outer endpoints belong to the calibration set, whereas the data law is supported on $y=2x-1=\pm r$. Put $B=0$ for the lower bound. All rules in the proof are conditional on a fixed history. The decoder can use the full public randomization. We first freeze it as well.

\paragraph{A bound that does not divide by a label probability.}
Write $K_s$ for the column of probabilities at $y=s$ and set
\[
 M_s=(K_s+K_{-s})/2,\qquad D_s=(K_s-K_{-s})/2,\qquad a=(1-r^2)/2 .
\]
The three vectors $D_r,D_1,M_1-M_r$ have zero sum in at most three dimensions, hence satisfy a nontrivial relation
\[
 tD_r=cD_1+d(M_1-M_r).
\]
The two target scores at $y$ are $(1+y^2\pm2y)/4$. Applying both to the relation, their ideal residuals are $(\pm(tr-c)-ad)/2$. A uniform error $e$ on each score changes either residual by at most $e$ times the sum of the absolute coefficients on the four probability columns. Thus
\begin{equation}\label{eq:linear}
 |tr-c|+a|d|\le 2e\{\max(|t|,|d|)+\max(|c|,|d|)\}.
\end{equation}
This argument holds for any feasible readouts, including limits of feasible errors. Write $\delta_* = a/4$. For $e\ge\delta_*$ use the trivial total variation bound one. Otherwise $t\ne0$, since at $t=0$ the left side is at least $a\max(|c|,|d|)$ and the right side strictly smaller for a nonzero pair. Normalize $t=1$, put $C=|c|,D=|d|$ and $b=2e<a/2$.

We have $\max(C,D)<1$. If $D\ge\max(1,C)$ then $aD\le2bD$ is impossible. If $C\ge\max(1,D)$ then $C-r\ge(1-r)C\ge a C>2b C$. Thus
\[
 |C-r|+aD\le b(1+\max(C,D))\le 2b .
\]
Interchanging the two inner columns and then, if needed, the two outer columns lets us use $D,C$ in the relation for the purpose of bounding total variation. Rearrangement gives
\[
 (1+D)K_r=(1-D)K_{-r}+(C+D)K_1+(D-C)K_{-1}.
\]
Subtract $(1+D)K_{-r}$ and bound the positive mass by the sum of positive coefficients. Hence
\[
 \mathrm{TV}(K_r,K_{-r})\le\frac{D+\max(C,D)}{1+D}
 \le r+(1-r)e/\delta_* .
\]
Indeed for $C\ge D$ subtract $r$ and bound the numerator by $(1-r)(|C-r|+aD)/a$. For $C<D$, $aD\le b(1+D)$ gives $2D/(1+D)\le 2b/a=e/\delta_*$. These arguments include unused symbols and rank-deficient score matrices.

\paragraph{Averaging the branch.}
The conditional laws of the public coin agree for both inputs, so total variation of the joint coin and label is the average branch variation. Since the preceding upper bound capped at one is concave, the conditional variation is at most $q$ in \eqref{eq:retention}. This step needs the budget after every past history. An unconditional budget across the entire experiment does not justify it.

\paragraph{Simulation from erasures.}
For two laws $P_+,P_-$ at distance $v\le q$, their common part has mass $1-v$ (take the minimum of their densities relative to their sum). Select a submeasure $H$ of that part of mass $1-q$. On an erasure sample from $H/(1-q)$. On observing the sign, use $(P_\pm-H)/q$. Ignore any branch of probability zero. This produces the correct joint coin and label without knowing the sign on erased rounds. The construction is measurable by taking the common coin law and the componentwise minimum of the finite conditional label probabilities, then scaling. Iterating the simulation with its generated history proves domination of every adaptive policy on the constant-outcome submodel. This is comparison by randomization in the sense of \citet{blackwell40}.

\paragraph{Attaining the comparison.}
Use the label order $-,0,+$. In the exact branch map the outer two inputs to their pure signs, and the central two to their own sign with probability $r$ and zero otherwise. The label values $(-1,0,1)$ recover $y$ in expectation. Values $(1,-r,1)$ recover $y^2$ since $r-r(1-r)=r^2$. These two readouts give the target scores. In the second branch map the outer inputs to the same pure signs, $-r$ to zero and $+r$ to the two outer labels with probabilities $(1-r)/2,(1+r)/2$. Use $(-1,-r,1)$ to recover $y$ and use the constant $(1+r^2)/2$ for $y^2$. The worst score error is $\delta_*$. In this branch the middle label means negative and either other label means positive. It reveals the entire input sign. Selecting this branch independently with probability $\min(1,\delta/\delta_*)$ gives exactly the claimed retention. The estimator ignores outcomes. The score errors in the second branch need not cancel, as the budget concerns magnitude.

Four labels can simply name all four inputs. They even permit \eqref{eq:cal} at the four nodes while revealing the central sign. In normalized units $R=2Q-1$ use values $\pm b_0,\pm a_0$ where $b_0=3/2$ and $a_0=1/(b_0-r)-r$. Here $0<a_0<1$ since $r(b_0-r)\le9/16$ and $(1+r)(b_0-r)=1+(1-r)(r+1/2)>1$. For $+r$ use the two-point law on $\{-a_0,b_0\}$ with mean $r$, and reflect for $-r$. The supports are disjoint and the variance is $(b_0-r)(a_0+r)=1$. At $+1$ mix the mean-one laws on $\{a_0,b_0\}$ and $\{-b_0,b_0\}$, whose variances straddle one, and reflect at $-1$. All constructions extend between adjacent nodes by constant-speed shortest arcs of the probability square roots, squared componentwise to return probabilities. The speed is at most $\pi/\min(1-r,2r)$, below 10 for $1/5\le r\le2/5$. No scoring requirement is imposed between nodes in this theorem.

\paragraph{A one-bit counterexample for cancellation alone.}
Drop the magnitude budget and require only that the two signed errors average to zero over the public coin at each input. Let $J,L$ be independent public fair signs. Send $H=\operatorname{sign}(y)$ at the two sampled points, $H=J$ at $+1$, and $H=L$ at $-1$. Put $f_b(y)=((1+y)/2-b)^2$, $A_b=(f_b(r)+f_b(-r))/2$ and $D_b=(f_b(r)-f_b(-r))/2$. Return the score
\[
 A_b+H\big[D_b+J(f_b(1)-A_b)+L(f_b(-1)-A_b)\big].
\]
At the inner points the two public terms vanish in expectation. At the right endpoint $\E H=\E HL=0$ and $\E HJ=1$, and at the left endpoint the roles reverse. Thus all four expected scores are correct for either outcome while every sampled sign is known. The same interpolation works on each branch. This counterexample uses arbitrary signed readouts. It does not qualify under the prescribed tally of Section~\ref{sec:ind}.

\subsection{Exact Risk with a Random Number of Signs}\label{app:beta}
Let $N\sim\mathrm{Binomial}(T,q)$ be independent of the signs, $P_0=\Pr(N=0)$ and $D=\sum_{n=1}^T\Pr(N=n)/n$. The target here is the sign mean $\theta$. If $P_0\ge D$, return the observed sign average when possible and zero otherwise. Its risk is $D(1-\theta^2)+P_0\theta^2$. A prior uniform on the two endpoints gives Bayes risk $P_0$, proving $F_T(q)=P_0$.

Otherwise choose $u>0$ solving
\begin{equation}\label{eq:root}
 \E\frac{u^2-N}{(N+u)^2}=0,\qquad
 F_T(q)=\E\frac{N}{(N+u)^2}.
\end{equation}
The left side has limit $P_0-D$ at zero and one at infinity. For $n>0$ its summand has positive derivative $2n(u+1)/(n+u)^3$. Divide the sum of observed signs by $N+u$. The risk equals the displayed value plus $\theta^2$ times the zero coefficient. This is the posterior mean under a $\mathrm{Beta}(u/2,u/2)$ prior on $(1+\theta)/2$, so constant risk is minimax. At $q=1$ this gives $u=\sqrt T$. If $q<1$, the full-observation least favorable prior with $u=\sqrt T$ incurs strictly greater Bayes risk after erasures. Indeed on the positive-probability event $N=0$ the full posterior mean has positive conditional variance. Total variance proves strictness at every finite $T$.
\end{document}